\documentclass{article}

\usepackage{arxiv}

\usepackage[utf8]{inputenc}
\usepackage[T1]{fontenc}
\usepackage[hidelinks]{hyperref}
\usepackage{url}
\usepackage{booktabs}
\usepackage{amsfonts}
\usepackage{multirow}
\usepackage{longtable}
\usepackage{nicefrac}
\usepackage{microtype}
\usepackage{graphicx}
\usepackage{xcolor}

\usepackage{natbib}
\setcitestyle{round}
\usepackage{doi}

\title{Measuring Systems Frailty in LLM-Based Clinical Tools: A Label-Free Framework for Detecting Interpretive Instability, Applied to ARDS Factor Extraction}

\date{}

\author{ 
	\href{https://orcid.org/0009-0001-0182-4947}{\includegraphics[scale=0.06]{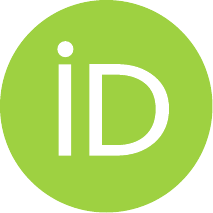}\hspace{1mm}Jason Lubken}\thanks{corresponding author} \\
 	University of Pennsylvania Health System\\
 	Philadelphia, PA \\
	\And
	\href{https://orcid.org/0000-0002-0413-7499}{\includegraphics[scale=0.06]{orcid.pdf}\hspace{1mm}Mary M. Lucas, PhD, RN} \\
 	University of Pennsylvania Health System\\
 	Philadelphia, PA \\
 	\And
	\href{https://orcid.org/0009-0000-2556-6885}{\includegraphics[scale=0.06]{orcid.pdf}\hspace{1mm}Shasshank Sethuraman} \\
 	College of Computer, Mathematical, and Natural Sciences\\
 	University of Maryland\\
 	College Park, MD \\
 	\And
	\href{https://orcid.org/0000-0002-6185-8049}{\includegraphics[scale=0.06]{orcid.pdf}\hspace{1mm}Barry D Fuchs, MD} \\
 	University of Pennsylvania Health System\\
 	Philadelphia, PA \\
}

\renewcommand{\headeright}{}
\renewcommand{\undertitle}{}
\renewcommand{\shorttitle}{\textit{Measuring systems frailty in LLM-based clinical tools}}

\begin{document}
\maketitle

\begin{abstract}
\textbf{Background:} Large language models (LLMs) are increasingly used to extract structured clinical information from free text using domain expert-authored natural-language specifications. However, the same specification applied repeatedly to the same clinical text may yield different categorical interpretations. Such instability represents a potentially observable dimension of systems frailty but can be difficult to identify from individual model outputs.

\textbf{Objective:} To develop and demonstrate a label-free framework for auditing the repeatability of LLM interpretations of domain expert-authored factor specifications within LLM-based clinical workflows.

\textbf{Methods:} We evaluated 19 clinician-authored radiographic factor specifications relevant to acute respiratory distress syndrome (ARDS) identification using a primary cohort of 276 chest radiograph reports and an external evaluation cohort of 250 MIMIC-CXR reports. Two locally deployed
LLMs were evaluated at temperatures of 0.3 and 0.7, with five independent generations per report-factor-model-temperature combination. Repeatability was characterized using unanimity, mean pairwise agreement, normalized entropy, Fleiss' $\kappa$, and Gwet's AC1, together with
categorical disagreement patterns and marginal response distributions.

\textbf{Results:} Repeatability varied across factor specifications, models, temperatures, and report populations. In the primary cohort, unanimity ranged from 49.4\% to 73.2\% across model-temperature combinations, and mean pairwise agreement ranged from 0.743 to 0.870. Corresponding ranges in MIMIC-CXR were 42.9\% to 62.4\% and 0.709 to 0.811, respectively. Pooled
factor-level pairwise agreement was lower in MIMIC-CXR for 16 of 19 specifications, although the direction and magnitude of cross-cohort differences varied. For some specifications, Fleiss' $\kappa$ increased despite lower observed agreement, accompanied by changes in marginal response distributions. Disagreement involving CONTRADICTED and NO DATA was prominent in both cohorts. Higher temperature was associated with lower agreement and higher response entropy in both models and cohorts, although relative factor rankings were largely preserved.

\textbf{Conclusions:} Repeated-generation analysis revealed substantial heterogeneity in the stability of LLM interpretations of clinician-authored specifications that would not be apparent from single outputs. Our findings suggest that interpretive repeatability is conditional on the specification, source data, models, and inference configurations under evaluation, rather than an
intrinsic property of specification quality. The proposed framework provides a reproducible label-free means of localizing and characterizing interpretive instability for further investigation, while neither establishing clinical correctness nor identifying the causes of disagreement. These findings support evaluating individual specifications using complementary agreement measures together with response distributions and disagreement composition.
\end{abstract}


\section{Introduction}\label{sec:introduction}
Large language models are increasingly used to extract structured clinical information from free text, with clinicians defining concepts of interest through natural-language instructions or questions. When a clinical extraction task is decomposed into individually defined factors, each factor functions as a specification item that the model must interpret across the population to which the system is applied. However, clinically reasonable specifications may produce variable model responses because of properties of the specification, limitations of the model, ambiguity or insufficient information in the underlying clinical text, or interactions among these sources. Such variability may not be apparent from inspection of a single model output.

Our health system developed and now deploys an automated alert system to facilitate the early recognition of acute respiratory distress syndrome (ARDS) to promote life-saving interventions. This program was developed over a decade ago using descriptors, documented by staff radiologists, that were most commonly found in narrative interpretations of chest radiographs performed on ARDS patients. With the goal of improving the accuracy of this recognition system we developed an LLM prompt that appeared to correctly classify the radiographic readings of patients with and without ARDS with reasonable accuracy. Prior to piloting the new program we wished to rigorously evaluate the individual value of all the discreet descriptions included within the prompt. 

This study develops and evaluates a label-free framework for characterizing the repeatability of LLM interpretations of clinician-defined factor specifications. For each clinical factor, we obtain repeated independent LLM generations for fixed clinical inputs and aggregate agreement across the corpus to characterize factor-level repeatability. Clinical outcome labels are not required for this analysis, and lower repeatability is treated as a diagnostic signal warranting further investigation and not as absolute evidence that a specification is incorrect. Importantly, observed repeatability may depend not only on the specification and model but also on the distribution of clinical evidence in the evaluation population. Repeatability estimates obtained from a narrowly selected cohort may therefore not generalize to other report populations.

We apply the framework to 19 clinician-defined radiographic factors (narrative descriptions) relevant to the identification of ARDS, initially evaluated in a deliberately curated, ARDS-enriched cohort of chest radiograph reports. We subsequently evaluate the same specifications and experimental configurations in an independently sampled cohort of ICU chest radiograph reports from MIMIC-CXR~\citep{johnsonMIMICCXRDatabase2024,johnsonMIMICCXRDeidentifiedPublicly2019}. We characterize overall and factor-level repeatability, categorical disagreement patterns, marginal response distributions, chance-corrected agreement, and robustness across models, temperatures, and evaluation cohorts. Because a factor may be interpreted consistently and still be incorrect, the objective is not to establish repeatability as a substitute for clinical validity or accuracy. Rather, we examine repeated-output stability as a label-free means of identifying variation in how clinician-authored specifications are interpreted, including the extent to which observed repeatability patterns persist across differently sampled clinical report populations.

\section{Background and Motivation}
\label{sec:background}

ARDS is a life-threatening condition whose identification includes interpretation of chest radiographic findings~\citep{theardsdefinitiontaskforceAcuteRespiratoryDistress2012}. In the motivating clinical use case for this study, radiographic assessment was decomposed into a set of clinician-defined factors that an LLM evaluates individually from chest radiology reports. This factorized approach makes each clinical concept an independently observable component of the extraction process.

The usefulness of such an approach depends in part on whether a factor is interpreted reproducibly when the same specification is applied repeatedly to the same clinical text. Repeated generations may produce different categorical interpretations even when the report, factor specification, prompt, model, and inference configuration are held constant. This represents a distinct reliability question from whether any individual response is clinically correct: a model may be consistently wrong, while disagreement may arise even when multiple responses are clinically plausible.

The central premise motivating this work is that this variability can be measured directly through repeated sampling without requiring an outcome label. Aggregating repeated-generation agreement across reports provides a means of characterizing each factor's repeatability and identifying where instability is concentrated. Such a screen cannot determine whether instability originates from the specification, source text, model, or their interaction, but it can localize factor specifications and report-specification combinations that warrant closer examination.

\section{Related Work}\label{sec:related_work}

\subsection{Automated identification of ARDS from clinical and radiology data}
Automated screening for ARDS predates the use of large language models (LLMs). At our institution, Azzam et al. developed and validated an automated electronic screening system that integrated information from multiple hospital data sources to identify mechanically ventilated patients meeting criteria for acute lung injury (ALI), now termed ARDS. Koenig et al. subsequently evaluated the system prospectively across medical and surgical intensive care units and reported high sensitivity and specificity for identifying ARDS, with substantially greater sensitivity than the contemporaneous manual screening process. These studies established the feasibility and potential clinical value of automated ARDS-family screening in critical care, while relying on structured criteria and conventional electronic data-processing approaches rather than generative language models~\citep{azzamValidationStudyAutomated2009,koenigPerformanceAutomatedElectronic2011}.

Natural language processing (NLP) has subsequently been applied more directly to the radiographic component of ARDS identification. Afshar et al. developed a computable ARDS phenotype that incorporated machine learning and NLP applied to radiology reports, demonstrating improved identification compared with a traditional keyword-based approach. More recently, Pathak et al. developed RespBERT, a transformer-based classifier of radiology notes for ARDS and evaluated it across two healthcare settings, illustrating both the potential of modern language representations and the continuing importance of validation across clinical environments~\citep{afsharComputablePhenotypeAcute2018, pathakRespBERTMultisiteValidation2025}.

Our study focuses on a clinical extraction approach in which radiographic concepts are decomposed into individually specified natural-language factors. Because each factor is queried separately, its behavior can be evaluated independently across reports, allowing the reliability of the specification itself to become an object of analysis.

\subsection{LLMs as clinical information-extraction specifications}

LLMs have increasingly been used to transform unstructured clinical narratives into structured, clinically meaningful variables. For example, McInerney et al. introduced CHiLL, in which domain experts specify clinically meaningful features using natural-language queries and an LLM extracts those features from clinical records for use in an interpretable linear prediction model. This approach demonstrates how natural-language descriptions can serve as an interface through which clinicians define the variables to be derived from unstructured records, rather than requiring the features to be encoded through conventional rules or task-specific supervised models~\citep{mcinerneyCHiLLZeroshotCustom2023}.

Other clinical information-extraction studies have shown that the performance of these systems depends materially on how the task is specified. Hu et al. evaluated GPT models for clinical named-entity recognition and improved performance through progressively richer prompt components, including task definitions, output-format requirements, annotation guidelines, error-informed instructions, and examples. Huang et al. similarly used an iterative systems-engineering approach to develop prompts for extracting structured information from pathology reports and reported that prompt design influenced extraction performance~\citep{huImprovingLargeLanguage2024, huangCriticalAssessmentUsing2024}.

Recent work has made the role of specification more apparent. Hein et al. developed a human-in-the-loop clinical extraction workflow in which discrepancies were classified according to their source, including those attributable to insufficient instructions or other specification issues, and the resulting error analysis informed iterative refinement of the extraction schema and prompts. Kothari et al., working in a clinical co-design setting with constrained access to domain experts, similarly found that a central challenge was not simply optimizing a prompt but precisely defining what information the application should surface. Their framework decomposed the clinical task into individually optimizable attributes that could be separately refined and validated~\citep{heinIterativeRefinementGoal2025, kothariWhenDomainExpert2026}. 

Together, these studies suggest that the natural-language instructions used for clinical extraction are not merely implementation details. They function as executable specifications of the clinical constructs the system is intended to recognize. Errors can therefore arise not only because a model lacks relevant capability or because the source text is difficult, but also because the intended clinical construct has been incompletely or ambiguously translated into a form that the model interprets reliably.

\subsection{Prompt sensitivity, reproducibility, and self-consistency}
The broader LLM literature provides substantial evidence that apparently minor differences in prompt specification can alter model behavior. In a clinical setting, Ceballos-Arroyo et al. collected naturally varying task instructions from physicians and found substantial differences in model performance across clinically reasonable alternative phrasings. The effect was observed across both general-purpose and clinical LLMs and, for some tasks, extended to differences in measured fairness. Thus, semantically plausible instructions from domain experts are not necessarily behaviorally interchangeable from the perspective of the model~\citep{ceballos-arroyoOpenClinicalLLMs2024}.

Other studies used repeated generation to characterize variability within an LLM's response distribution. Wang et al. introduced self-consistency as a decoding strategy in which multiple reasoning paths are sampled and the answer supported across those paths is selected, demonstrating that repeated generations can contain information not represented by a single deterministic output. SelfCheckGPT subsequently used disagreement among stochastic generations as a black-box, zero-resource signal of possible nonfactuality. Importantly, however, consistency is not equivalent to correctness: SAC<sup>3</sup> demonstrated that self-consistency alone can fail when a model produces stable but erroneous responses and therefore augmented repeated sampling with semantically equivalent question perturbations and cross-model comparisons~\citep{wangSelfConsistencyImprovesChain2023, manakulSelfCheckGPTZeroResourceBlackBox2023, zhangSAC3ReliableHallucination2023}. 

Repeated-response inconsistency has also been used in medical applications. Lucas et al. used self-consistency to identify medical questions for which LLM generations disagreed and then applied an iterative ensemble-reasoning approach specifically to those unstable instances, improving response consistency and, for several models, question-answering performance. In this setting, repeated disagreement was used to identify instances on which additional inference was warranted rather than to evaluate the specification of the task itself~\citep{lucasReasoningLargeLanguage2024}.

More recent clinical information-extraction studies have directly quantified repeated-run reproducibility. Sun et al. evaluated six LLMs on 163 bladder-cancer records across 10 repeated runs and used Fleiss' kappa to quantify consistency of extracted clinical variables, demonstrating that reproducibility can differ substantially across models and extraction conditions. Hsu et al. classified 385 pharmacogenomic recommendations 20 times with each of two LLMs and used within- and between-model inconsistency to prioritize cases for manual review. These studies demonstrate that repeated generations can support reliability assessment and can reduce the burden of indiscriminate expert review~\citep{sunEvaluatingReliabilityLarge2025, hsuExtractingClinicalGuideline2025}.

The distinction between reproducibility under a fixed specification and robustness to changes in that specification has also received increasing attention. Liu et al. evaluated clinical mobility-information extraction across repeated samples, multiple temperatures, models, and natural prompt paraphrases, explicitly distinguishing intra-prompt reproducibility from inter-prompt robustness and jointly reporting predictive performance and Fleiss' kappa. Outside the clinical domain, Chen et al. introduced semantic stability as the consistency of responses across repeated executions, and used it to incorporate stability feedback into iterative prompt optimization. These studies establish that response stability is itself a measurable property relevant to prompt quality and system reliability, rather than merely noisy variation to be suppressed~\citep{liuReproducibilityRobustnessLarge2026, chenPromptStabilityMatters2026}.

Taken together, these prior studies have established several components relevant to the present work. LLMs can extract clinician-defined structured variables from clinical text; clinically reasonable changes in instructions can materially alter their behavior; repeated generations can quantify reproducibility and uncertainty without requiring a reference answer; variable-level consistency can be measured across a clinical corpus; and unstable outputs can be used to prioritize cases for expert review. Recent work has additionally treated stability as an explicit property of prompt quality and has shown the value of decomposing clinical extraction tasks into attributes that can be independently refined.

The present study builds on this previous work but changes the object being diagnosed. Rather than asking whether a particular patient-level output is uncertain, whether one model is more reproducible than another, or which of several whole-prompt formulations performs best, we treat each clinician-defined clinical factor as a specification item whose interpretation should be reproducible across the population to which it is applied. Repeated generations are aggregated across patients to estimate the repeatability of each factor independently of the ARDS outcome label. Low repeatability is not assumed to establish that the factor is clinically incorrect or that poor wording is necessarily the cause of the instability, but rather is considered as a screening signal that a factor may warrant review.

To our knowledge, prior work has not used fixed-prompt stochastic repeatability to characterize individual clinician-defined extraction factors and identify factor-level patterns warranting targeted review. The initial screening step does not require outcome labels. Because instability may also arise from model-specific limitations or ambiguity in the source text, we frame our method as a label-free specification-reliability screen rather than as a test of correctness or clinical validity.

\section{Methods}

\subsection{Study setting, cohort, and data}

This study evaluated two cohorts of chest radiograph reports assembled using different sampling strategies. The primary cohort comprised 276 patients with chest radiography reports collected in the context of an ARDS triage use case at Penn Medicine. The cohort was enriched for ARDS, with 202 patients classified as ARDS-positive and 74 as ARDS-negative by the Critical Care attending physician. For the present analysis, the input unit was a single de-identified radiology report associated with each patient.

To examine whether factor-level repeatability patterns persisted in a separately sampled clinical report population, we constructed an external evaluation cohort by linking MIMIC-CXR (version 2.1.0) radiographic studies to MIMIC-IV~\citep{johnsonMIMICIV2024,johnsonMIMICIVFreelyAccessible2023} hospital admission and ICU-stay records using shared de-identified patient identifiers and matching study timestamps to hospital admission and ICU-stay intervals. From an initial pool of 110,892 inpatient chest radiographic studies, 52,119 were identified as occurring during documented ICU stays. For each hospital admission, we selected the earliest chest radiograph obtained during an ICU stay and retained the study if it occurred within 48 hours of the corresponding ICU-stay admission time. For patients with multiple eligible hospital admissions, only the earliest eligible admission was retained, yielding 10,571 candidate patients. From this population, 250 reports were randomly sampled using a fixed random seed (42), with one report per patient.

Unlike the primary cohort, the external evaluation cohort was not deliberately enriched for ARDS and did not undergo manual ARDS or factor-level annotation for this study. Both cohorts were evaluated using the same 19 clinician-authored radiographic factor specifications and the same model-temperature configurations and repeated-generation protocol. Clinical outcome labels were not provided to the language models or used to calculate repeatability measures in either cohort, therefore the analysis was label-free.

In both cohorts, all included cases had an available radiology report, and all repeated model outputs required for the reliability analyses were complete and no missing-data procedures were required.

All model inference was performed within our institutional computing environment.

\subsection{Clinical factor specifications}

In collaboration with a pulmonary and critical care physician with expertise in ARDS, the radiographic assessment was decomposed into 19 discrete clinical factors. Each factor represented a specific radiographic finding relevant to ARDS identification and was expressed as a natural-language specification that could be evaluated independently against a single radiology report. Examples included whether the report described bilateral pulmonary opacities, whether findings were unilateral, and whether pleural effusions were present. The complete factor specifications are provided in Supplementary Table~\ref{tab:factor_mapping}.

For each report-factor pair, the language model was required to return a structured JSON response containing an integer prediction taking one of three values, and a brief free-text explanation. A prediction of 1 indicated that the report contained evidence that the specified factor condition was present (CONFIRMED); -1 indicated evidence that the factor condition was mentioned as being absent (CONTRADICTED); and 0 indicated that the report did not contain information to confirm or deny the condition. The value 0 therefore represented an explicit NO DATA response rather than a missing model output. The accompanying free-text explanation was retained as part of the generation output but was not used to calculate the categorical repeatability measures reported in this study.

Each clinical factor was also assigned a clinician-defined direction indicating whether its presence would be expected to provide supporting or opposing evidence for ARDS. This directionality was maintained as external clinical metadata and was not included in the language model prompt. The language model was therefore asked only to interpret the radiographic evidence relevant to an individual factor, rather than to determine the factor's clinical importance or make an overall ARDS classification.

Each factor specification was treated as an individual specification item whose interpretation could be evaluated independently. This distinction was central to the study design: the objective was not to assess whether the language model could make a final ARDS diagnosis, but to determine how reproducibly it interpreted a fixed set of clinician-authored specifications when applied to the same clinical text.

\subsection{Repeated-generation experimental design}

A repeated-generation design was used to quantify within-input variability in model interpretation. For each combination of radiology report, factor specification, language model, and temperature, five independent generations were obtained. The primary experiments examined specification repeatability using Gemma4-E4B~\footnote{https://ai.google.dev/gemma/docs/core} and GPT OSS 20B~\footnote{https://openai.com/index/introducing-gpt-oss/} at temperatures of 0.3 and 0.7.

Within each experiment, the same radiology report, factor specification, prompt, response schema, model, and generation settings were used for all five repetitions, with each repetition executed as a separate, stateless inference call, such that no output from a previous generation was provided to subsequent generations. Differences among the five responses were therefore observed under repeated, independent generation with the report, specification, model, prompt, and generation configuration held constant.

By sampling the same report-specification pair multiple times, the analysis aimed to capture whether repeated generations converged on the same categorical interpretation or produced different responses under otherwise identical conditions. Any resulting disagreement was interpreted as a measure of repeatability rather than correctness. This is based on our premise that variation across repeated generations identifies a report-specification combination for which the model's interpretation is unstable, but does not by itself establish the source of that instability. Disagreement may arise from ambiguity in the factor specification, stochastic model behavior, ambiguity in the source report, or interactions among these sources. Accordingly, repeatability metrics were used to identify specifications warranting further investigation rather than to determine whether an individual model response was clinically correct.

Temperatures of 0.3 and 0.7 were selected to evaluate whether observed reliability patterns persisted across different levels of sampling stochasticity, with temperature treated as an experimental condition rather than as a mechanism for correcting unreliable specifications. Reliability was therefore assessed separately within each model-temperature combination.

This process was applied independently to both cohorts.  

\subsection{Model inference and experimental setup}

Model inference was performed locally using llama.cpp within the institutional computing environment. The primary experiments used \textit{gemma-4-E4B-it-IQ4\_XS} and \textit{gpt-oss-20b-Q4\_K\_M}, downloaded from their respective HuggingFace repositories. For each experimental setting, model identity, temperature, context configuration, output-token limit, sampling parameters, prompt components, factor specifications, response schema, and case set were fixed and recorded. 

Responses were constrained using a JSON Schema~\citep{wrightJSONSchema-2020-12} requiring two fields: an integer prediction restricted to -1, 0, or 1, and a brief free-text explanation as defined in Section 4.2. Responses that failed validation against the predefined JSON schema were regenerated, with a maximum of 10 generation attempts. Responses that remained invalid after the permitted retries were recorded as failed calls.

Each model-temperature combination was treated as a distinct experimental setup. To support reproducibility and prevent accidental mixing of outputs from different configurations, each experiment was accompanied by metadata describing the model, temperature,  cohort identity, factor specification file, response schema, input case set, column mappings, prompt components, and hashes of relevant input files. Execution parameters that affected throughput but did not alter the scientific condition, such as the number of parallel workers or retry timing, were recorded separately and were not used to define a new experimental condition.

Before statistical analysis, automated integrity checks were performed to verify completeness of the expected report-factor-generation combinations, consistency of factor metadata and clinical labels across repeated outputs, and the presence of the expected number of repeated generations. Designated development or test runs were excluded from the analytic dataset. Only experiments passing these integrity checks were included in the reliability analyses.

\subsection{Repeatability measures and aggregation}

Repeatability was characterized using complementary descriptive and chance-adjusted agreement measures. We used multiple metrics because no single statistic fully captures variability in repeated categorical generations. All three response values (-1, 0, and 1) were treated as valid response categories; in particular, 0 represented insufficient information (NO DATA) and was not treated as missing data. 

Unanimity was defined as the proportion of report-specification combinations for which all five repeated generations returned the same prediction. This provided a strict and directly interpretable measure of exact repeatability.  Pairwise agreement was calculated across the 10 unique pairs of the five repeated generations for each report-specification combination. Unlike unanimity, which requires complete agreement across all repetitions, pairwise agreement captures partial consistency when only one or a small number of generations differ.  We used normalized Shannon entropy to quantify dispersion across the three possible response categories within each set of five generations. Entropy was normalized by the maximum possible entropy for three categories, yielding values from 0 to 1, where 0 indicated identical predictions across all repetitions and higher values indicated greater response dispersion.

We additionally calculated two chance-adjusted agreement statistics. Fleiss' kappa ($\kappa$) was used to quantify agreement among the five repeated generations beyond what is expected by chance. For factor-level estimates, each report was treated as an item and the five generations as repeated ratings assigned to one of the three response categories. Gwet's AC1~\citep{gwetComputingInterraterReliability2008} was calculated as a complementary chance-adjusted measure because $\kappa$ can be sensitive to highly imbalanced category prevalence, which may occur when a specification frequently produces the same response category, including NO DATA.

Unanimity, pairwise agreement, and normalized entropy were first calculated separately for each report-factor pair within each model-temperature combination. Overall summaries of each model-temperature combination were obtained by averaging these report-level measurements across the 19 factors and the reports within each cohort (276 for the primary cohort and 250 for the external MIMIC-CXR cohort). Factor-level summaries were obtained by averaging the corresponding report-level measurements across reports within each model-temperature combination, separately for each cohort.

Fleiss' $\kappa$ and Gwet's AC1 were calculated separately for each factor within each model-temperature combination, treating the reports as rated items and the five repeated generations as categorical ratings. These coefficients were not calculated independently for individual report-factor pairs.

For pooled factor-level presentation, descriptive repeatability metrics were averaged across the four model-temperature combinations. The reported mean $\kappa$ and AC1 values were arithmetic means of the four model-temperature-specific coefficients, rather than being recalculated after combining generations across models or temperatures. Marginal response distributions were calculated from individual categorical generations and reported separately from the repeatability measures.

The categorical composition of each five-generation response set was also characterized. Response-count patterns were summarized according to the number of generations assigned to each category. Separately, non-unanimous evaluations were classified into mutually exclusive disagreement categories according to whether the observed responses included CONFIRMED and CONTRADICTED, CONFIRMED and NO DATA, CONTRADICTED and NO DATA, or all three categories. These summaries characterized the form of disagreement without assigning clinical correctness to any individual response.

\subsection{Factor-level repeatability and response distributions}

Factor-level repeatability was examined across the 19 clinician-authored specifications. For each specification, unanimity, mean pairwise agreement, and mean normalized entropy were summarized across reports within each cohort (276 for the primary cohort and 250 for the external MIMIC-CXR cohort), separately for each model-temperature combination. Pooled descriptive estimates were subsequently obtained by averaging across the four model-temperature combinations within each cohort, corresponding to 1,104 and 1,000 report-by-combination evaluations per factor in the primary and external cohorts, respectively.

The corresponding factor-level Fleiss' $\kappa$ and Gwet's AC1 estimates were calculated separately within each model-temperature combination and averaged across the four for descriptive presentation. Observed agreement and chance-corrected agreement were examined together because the latter depend on marginal response-category frequencies.

To characterize uncertainty in the experiment-specific Fleiss' $\kappa$ estimates, 95\% confidence intervals were obtained using 2,000 bootstrap resamples at the report level. Within each factor and model-temperature combination, the 276 reports were sampled with replacement, with all five repeated generations retained together for each sampled report. Fleiss' $\kappa$ was recalculated for each bootstrap sample, and confidence limits were defined using the 2.5th and 97.5th percentiles of the bootstrap distribution

Marginal distributions of CONTRADICTED, NO DATA, and CONFIRMED were calculated from the individual generations, separately for each cohort. Each factor contributed 5,520 generations in the primary cohort and 5,000 generations in the external MIMIC-CXR cohort across the four model-temperature combinations. These distributions provided context for interpreting agreement, particularly when one response category predominated.

Specifications were compared descriptively to characterize heterogeneity in repeatability. No composite quality score or fixed threshold was used to classify specifications as valid or invalid. Factors exhibiting comparatively lower agreement or greater response dispersion were identified as candidates for further investigation, with estimates specific to each model-temperature combination retained to distinguish recurring patterns from variation across experimental conditions.

Repeatability was not interpreted as clinical correctness or as direct evidence of specification ambiguity. All specifications were retained in the analysis regardless of their observed repeatability.

\subsection{Cross-model and temperature robustness}

To examine the persistence of factor-level repeatability patterns across experimental conditions, unanimity, mean pairwise agreement, normalized entropy, Fleiss' $\kappa$, Gwet's AC1, and marginal response distributions were examined separately for each model-temperature combination. Model-temperature-specific estimates were compared descriptively to characterize whether factors exhibited recurring patterns of relatively high or low repeatability or substantial variation across setups.

Temperature robustness was evaluated by pairing factor-level estimates at temperatures 0.3 and 0.7 within each model. For each repeatability metric, Spearman's rank correlation ($\rho$) was calculated across the 19 paired factors to quantify the preservation of relative factor ordering between temperatures.

Absolute changes were evaluated by calculating the within-factor difference between temperatures 0.7 and 0.3. Mean signed differences summarized the direction and magnitude of temperature-associated changes across factors, while mean and maximum absolute differences characterized their magnitude irrespective of direction.

These analyses distinguished preservation of relative factor ordering from changes in the absolute values of repeatability metrics. Comparisons were descriptive and were not intended to establish clinical correctness, attribute observed variation to a particular causal mechanism, or rank models by diagnostic performance.

\subsection{Cross-cohort evaluation}

To examine the consistency of specification-level repeatability findings across differently sampled clinical report populations, we compared results from the primary ARDS-enriched cohort from our institution and the external MIMIC-CXR cohort using the same 19 factor specifications, language models, temperatures, structured response schema, and five-generation sampling protocol in both cohorts. Each cohort was analyzed independently before cross-cohort comparisons were performed.

Overall repeatability was compared across cohorts within each model-temperature combination using unanimity, mean pairwise agreement, and normalized entropy. We also examined the distribution of five-generation response-count patterns and the categorical composition of disagreement, including disagreements involving CONFIRMED, CONTRADICTED, and NO DATA.

At the factor level, pooled repeatability estimates were compared for the 19 matched specifications. Cross-cohort differences were calculated as the external-cohort estimate minus the primary-cohort estimate. Marginal response distributions were examined to contextualize changes in observed agreement, particularly for specifications exhibiting substantial shifts in the relative frequencies of the three response categories.

Fleiss' $\kappa$ and Gwet's AC1 were calculated separately within each cohort and model-temperature combination, following the methods described above. For descriptive cross-cohort comparisons, factor-level coefficients were averaged across the four configurations within each cohort. Changes in chance-corrected agreement were examined alongside changes in observed pairwise agreement and marginal response prevalence.

To evaluate whether temperature-related patterns persisted across cohorts, we compared mean changes in factor-level repeatability between temperatures 0.3 and 0.7 and the corresponding Spearman rank correlations across the 19 factors.

Because the cohorts differed in sampling strategy and potentially in their underlying distributions of clinical evidence, cross-cohort analyses were descriptive and not intended to attribute observed differences to a specific causal mechanism.

\subsubsection*{Ethics approval and informed consent}

The primary cohort consisted of retrospective chest radiography reports from patients treated at the Hospital of the University of Pennsylvania. The University of Pennsylvania Institutional Review Board reviewed the project (Protocol No. 26-9192) and determined that it did not meet the regulatory definition of research involving human subjects. Accordingly, further IRB approval and informed consent were not required.

The external evaluation used de-identified data from the MIMIC-CXR and MIMIC-IV databases. The collection of patient information and creation of these research resources were reviewed by the Institutional Review Board of Beth Israel Deaconess Medical Center, which granted a waiver of informed consent and approved data sharing. Access to the databases was governed by the applicable PhysioNet data use agreements.

No patients were contacted, and no clinical interventions were performed as part of the present study.

\subsubsection*{Reporting guideline}

This study is reported in accordance with the TRIPOD-LLM reporting guideline for studies using large language models. A completed TRIPOD-LLM checklist is provided in Supplementary Section~\ref{tripod-llm}.

\section{Results}

We first present the repeated-generation analyses conducted in the primary cohort (Sections 5.1-5.5), including overall repeatability, categorical disagreement patterns, factor-level heterogeneity, chance-corrected agreement, and temperature robustness. We then compare these findings with those obtained in the external MIMIC-CXR evaluation cohort (Section 5.6). Complete results for the external cohort are provided in Supplementary Section S2.

\subsection{Overall repeatability and patterns of categorical disagreement}

Table~\ref{tab:repeatability_metrics} summarizes within-combination repeatability across the four model-temperature combinations using unanimity, pairwise agreement, modal-response measures, and normalized entropy.

\begin{table}[ht]
\centering
\caption{Repeatability metrics for the primary cohort. Repeatability metrics for the external MIMIC-CXR cohort are in Supplemental Table~\ref{tab:mimic_repeatability_metrics}}
  \label{tab:repeatability_metrics}
\resizebox{\textwidth}{!}{%
\begin{tabular}{@{}llllllll@{}}
\toprule
\multicolumn{1}{c}{Model} & \multicolumn{1}{c}{Temperature} & \multicolumn{1}{c}{Unanimous rate (n)} & \multicolumn{1}{c}{Modal tie rate (n)} & \multicolumn{1}{c}{\begin{tabular}[c]{@{}c@{}}Mean pairwise \\ agreement\end{tabular}} & \multicolumn{1}{c}{\begin{tabular}[c]{@{}c@{}}Median pairwise \\ agreement\end{tabular}} & \multicolumn{1}{c}{\begin{tabular}[c]{@{}c@{}}Mean normalized \\ entropy\end{tabular}} & \multicolumn{1}{c}{\begin{tabular}[c]{@{}c@{}}Median normalized \\ entropy\end{tabular}} \\ \midrule
Gemma-4-E4B               & 0.3                             & 0.732 (3840)                         & 0.005 (n=25)                       & 0.870                                                                                  & 1.0                                                                                      & 0.142                                                                                  & 0.000                                                                                    \\
Gemma-4-E4B              & 0.7                             & 0.704 (3692)                         & 0.005 (27)                       & 0.854                                                                                  & 1.0                                                                                      & 0.159                                                                                  & 0.000                                                                                    \\
GPT OSS 20B               & 0.3                             & 0.551 (2891)                         & 0.014 (71)                       & 0.773                                                                                  & 1.0                                                                                      & 0.248                                                                                  & 0.000                                                                                    \\
GPT OSS 20B               & 0.7                             & 0.494 (2590)                         & 0.016 (82)                       & 0.743                                                                                  & 0.6                                                                                      & 0.280                                                                                  & 0.455                                                                                    \\ \bottomrule
\end{tabular}%
}

\end{table}

Across the 19 factors, Gemma exhibited higher within-combination repeatability than GPT-OSS at both temperature settings (Table 1). At temperature 0.3, Gemma achieved unanimous agreement in 73.2\% of report-factor pairs (3,840/5,244), compared with 55.1\% for GPT-OSS (2,891/5,244). Increasing temperature from 0.3 to 0.7 was associated with reduced unanimity for both models, declining from 73.2\% to 70.4\% for Gemma and from 55.1\% to 49.4\% for GPT OSS. The observed reduction was larger for GPT OSS (5.7 percentage points) than for Gemma (2.8 percentage points).

Mean pairwise agreement and normalized entropy showed corresponding patterns, indicating greater response variability for GPT OSS and at the higher temperature setting. Although median pairwise agreement reached 1.0 for both models at temperature 0.3, this reflected the predominance of unanimous response patterns rather than uniformly high agreement across all report-factor pairs. Modal ties were uncommon across combinations (0.5-1.6\%), indicating that five repeated generations generally produced a unique modal response, although the stability and correctness of that response cannot be established from these metrics alone.

\begin{table}[htbp]
\centering
\caption{Patterns of disagreement for the primary cohort. Patterns for the external MIMIC-CXR cohort are in Supplemental Table~\ref{tab:mimic_disagreement_patterns}}
  \label{tab:disagreement_patterns}

\begin{tabular}{@{}lllll@{}}
\toprule
Pattern & Gemma, T=0.3    & Gemma, T=0.7    & GPT OSS, T=0.3  & GPT OSS, T=0.7  \\ \midrule
2-2-1   & 25 (0.477\%)    & 27 (0.515\%)    & 71 (1.354\%)    & 82 (1.564\%)    \\
3-1-1   & 26 (0.496\%)    & 42 (0.801\%)    & 104 (1.983\%)   & 117 (2.231\%)   \\
3-2-0   & 508 (9.687\%)   & 595 (11.346\%)  & 946 (18.040\%)  & 1082 (20.633\%) \\
4-1-0   & 845 (16.114\%)  & 888 (16.934\%)  & 1232 (23.494\%) & 1373 (26.182\%) \\
5-0-0   & 3840 (73.227\%) & 3692 (70.404\%) & 2891 (55.130\%) & 2590 (49.390\%) \\ \bottomrule
\end{tabular}
\end{table}

Analysis of response-count patterns further characterized the structure of within-combination disagreement (Table~\ref{tab:disagreement_patterns}). Complete unanimity (5-0-0) was the most frequent pattern across all model-temperature combinations. Among non-unanimous report-factor pairs, the 4-1-0 pattern predominated, accounting for 60.2\% of Gemma's non-unanimous observations and 52.4\% of GPT-OSS's at temperature 0.3. This indicates that most observed disagreements involved a single response differing from an otherwise consistent set of four generations.

Narrow-majority patterns (3-2-0) were more frequent for GPT-OSS than for Gemma. At temperature 0.7, these patterns occurred in 20.6\% of GPT-OSS report-factor pairs, compared with 11.3\% for Gemma. This indicates a greater frequency of closely divided categorical responses under identical report-factor inputs. However, response-count patterns alone do not distinguish disagreement between substantive interpretations from disagreement involving NO DATA, nor do they establish whether variability originates from the factor specification, report content, or model-specific behavior.

\begin{table}[htbp]
\centering
\caption{Distribution of categorical response patterns across five repeated generations by model and temperature for the primary cohort. Distribution for the external MIMIC-CXR cohort are in Supplemental Table~\ref{tab:mimic_response_patterns}}
  \label{tab:response_patterns}
\begin{tabular}{@{}lllll@{}}
\toprule
Response pattern & Gemma, T=0.3 & Gemma, T=0.7 & GPT OSS, T=0.3 & GPT OSS, T=0.7 \\ \midrule
Unanimous                 & 3,840 (73.2\%)        & 3,692 (70.4\%)        & 2,891 (55.1\%)          & 2,590 (49.4\%)          \\
CONFIRMED-CONTRADICTED    & 72 (1.4\%)            & 88 (1.7\%)            & 298 (5.7\%)             & 247 (4.7\%)             \\
CONFIRMED-NO DATA         & 598 (11.4\%)          & 682 (13.0\%)          & 395 (7.5\%)             & 437 (8.3\%)             \\
CONTRADICTED-NO DATA      & 683 (13.0\%)          & 713 (13.6\%)          & 1,485 (28.3\%)          & 1,771 (33.8\%)          \\
All three categories      & 51 (1.0\%)            & 69 (1.3\%)            & 175 (3.3\%)             & 199 (3.8\%)             \\ \bottomrule
\end{tabular}
\begin{minipage}{0.9\textwidth} 
    \small
    \textit{Note: Values represent the number and percentage of report-factor pairs. Each combination comprises 276 reports and 19 factors, with five independent generations per pair. Categories are mutually exclusive. Unanimous indicates five identical responses. The three two-category disagreement patterns indicate that only the specified categories occurred irrespective of their relative frequencies. The final category indicates that all three response categories occurred among the five generations. Percentages use all 5,244 report-factor pairs as the denominator and may not sum to exactly 100\% because of rounding.}
  \end{minipage}
\end{table}

Across all model-temperature combinations, unanimous responses represented the most frequent response pattern, accounting for 49.4\%-73.2\% of report-factor pairs (Table~\ref{tab:response_patterns}). Among non-unanimous observations, disagreement involving NO DATA and one substantive category predominated. In particular, CONTRADICTED-NO DATA disagreement accounted for 13.0\%-33.8\% of all report-factor pairs, while CONFIRMED-NO DATA disagreement accounted for 7.5\%-13.0\%. Disagreement exclusively between CONFIRMED and CONTRADICTED was comparatively uncommon (1.4\%-5.7\%).

These patterns indicate that a substantial component of response variability involved distinguishing the presence of substantive evidence from insufficient information, rather than exclusively alternating between opposing substantive interpretations. This distinction was observed across both models and temperature settings, although its frequency varied by model-temperature setup.

The composition of disagreement also differed between models. GPT-OSS exhibited a greater frequency of CONTRADICTED-NO DATA disagreement, whereas Gemma exhibited higher overall unanimity. Nevertheless, the presence of similar disagreement categories across model-temperature combinations suggests that examining repeatability at the individual-factor level may help identify recurring patterns of interpretation and candidate specifications for closer review.

\subsection{Heterogeneity in factor-level repeatability}

Pooled factor-level analysis revealed substantial heterogeneity in repeatability across the 19 specifications (Table~\ref{tab:pooled_factor_repeatability}). Mean pairwise agreement ranged from 0.672 to 0.930, while unanimous response rates ranged from 38.8\% to 86.1\%. The `Consolidation-edema pattern` factor exhibited the lowest pooled agreement (0.672), whereas the factor concerning `Bilateral airspace opacities` exhibited the highest (0.930).

\begin{table}[htbp]
\centering
\caption{Pooled factor-level repeatability and marginal response distributions across the 19 factors for the primary cohort. Results for the external MIMIC-CXR cohort are in Supplemental Table~\ref{tab:mimic_response_patterns}. (The clinician-authored factor specifications are provided in full in the supplementary material; shortened descriptive labels are used in the table for readability)}
  \label{tab:pooled_factor_repeatability}
\resizebox{\textwidth}{!}{%
\begin{tabular}{@{}lllllll@{}}
\toprule
Factor                                  & Unanimous (\%) & \begin{tabular}[c]{@{}l@{}}Mean pairwise \\ agreement\end{tabular} & \begin{tabular}[c]{@{}l@{}}Mean normalized \\ entropy\end{tabular} & CONTRADICTED (\%) & NO DATA (\%) & CONFIRMED (\%) \\ \midrule
Consolidation-edema pattern             & 38.8           & 0.672                                                              & 0.364                                                              & 16.6              & 47.2         & 36.2           \\
Bilateral aspiration pneumonia          & 51.6           & 0.765                                                              & 0.254                                                              & 19.7              & 70.4         & 9.9            \\
Upper-lobe opacities                    & 54.5           & 0.769                                                              & 0.248                                                              & 25.1              & 58.0         & 16.9           \\
Atelectasis with superimposed process   & 54.0           & 0.770                                                              & 0.250                                                              & 13.6              & 56.4         & 29.9           \\
Explained by atelectasis alone          & 55.3           & 0.773                                                              & 0.250                                                              & 76.6              & 14.4         & 9.0            \\
Bilateral pneumonia                     & 57.6           & 0.784                                                              & 0.232                                                              & 16.5              & 45.9         & 37.6           \\
Perihilar opacities                     & 55.9           & 0.786                                                              & 0.231                                                              & 8.2               & 55.2         & 36.6           \\
Basilar and non-basilar opacities       & 60.0           & 0.798                                                              & 0.222                                                              & 7.0               & 51.3         & 41.7           \\
Explained by nodules alone              & 59.0           & 0.802                                                              & 0.214                                                              & 82.0              & 17.3         & 0.7            \\
Basilar-only opacities                  & 60.2           & 0.803                                                              & 0.215                                                              & 70.3              & 11.8         & 17.9           \\
Purely interstitial pattern             & 60.8           & 0.805                                                              & 0.214                                                              & 71.5              & 24.0         & 4.5            \\
Multifocal patchy bilateral infiltrates & 62.1           & 0.807                                                              & 0.210                                                              & 10.2              & 28.7         & 61.1           \\
Middle-lobe opacities                   & 62.7           & 0.817                                                              & 0.198                                                              & 10.2              & 76.1         & 13.7           \\
Explained by effusion alone             & 65.3           & 0.825                                                              & 0.191                                                              & 84.1              & 9.7          & 6.1            \\
Purely vascular pattern                 & 66.8           & 0.837                                                              & 0.179                                                              & 85.1              & 10.1         & 4.8            \\
Ground-glass edema pattern              & 66.9           & 0.844                                                              & 0.171                                                              & 5.2               & 57.3         & 37.5           \\
Lower-lobe opacities                    & 76.1           & 0.882                                                              & 0.127                                                              & 4.2               & 33.2         & 62.7           \\
Unilateral-only findings                & 85.0           & 0.925                                                              & 0.084                                                              & 91.9              & 3.6          & 4.5            \\
Bilateral airspace opacities            & 86.1           & 0.930                                                              & 0.077                                                              & 4.3               & 7.7          & 88.0           \\ \bottomrule
\end{tabular}%
}
\begin{minipage}{0.9\textwidth}
    \small
    \textit{Note: Repeatability metrics were calculated separately for each report-factor pair within each model-temperature combination using five independent generations, then pooled across the four combinations. Each factor contributed 1,104 evaluations (276 reports × 4 model-temperature combinations) and 5,520 individual generations. Unanimity represents the proportion of evaluations in which all five responses were identical. Mean pairwise agreement represents the average proportion of agreeing response pairs among the five generations. Mean normalized entropy quantifies categorical response variability, with higher values indicating greater variability. Marginal response percentages represent the distribution of individual generations across CONTRADICTED, NO DATA, and CONFIRMED. Pooled estimates describe repeatability across the tested combinations and do not establish clinical correctness or specification validity.}
  \end{minipage}
\end{table}

Marginal response distributions also varied considerably across factors. Some specifications produced predominantly CONTRADICTED or NO DATA responses, whereas others exhibited more balanced categorical distributions. These findings highlight the importance of examining response composition alongside repeatability, as repeated selection of a dominant response category does not independently establish correct interpretation.

The pooled estimates summarize repeatability across the tested model-temperature combinations but do not establish whether observed instability is consistent across models and temperatures or concentrated in particular combinations. Combination-specific analyses were therefore used to examine the reproducibility of factor-level patterns across experimental settings.

\subsection{Factor-level repeatability}

\begin{figure}[htbp]
	\centering
	\includegraphics[width=1\textwidth]{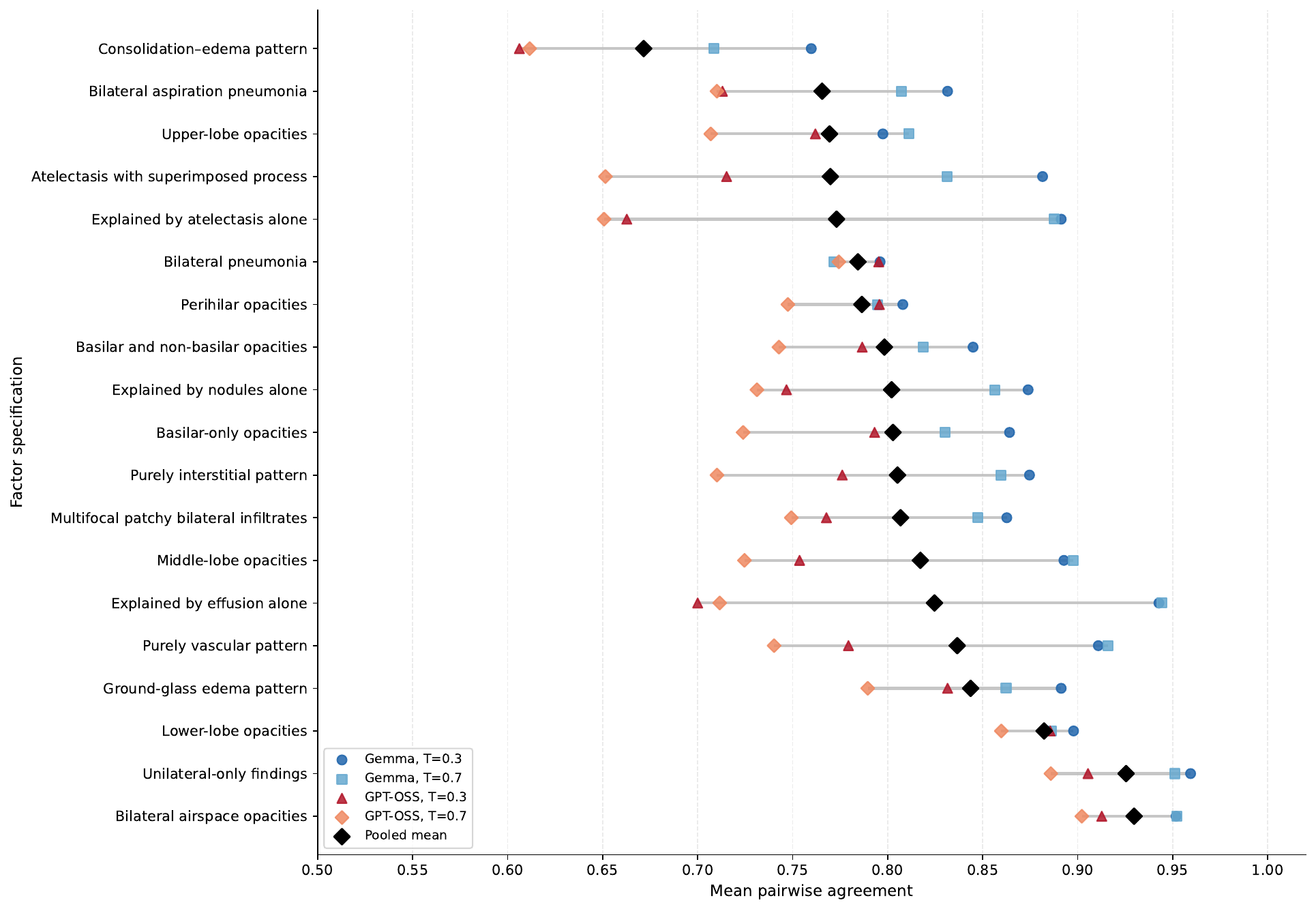}
    \caption{Factor-level repeatability across model-temperature combinations for the primary cohort. Factor-level plot for the external MIMIC-CXR cohort is in Supplemental Figure~\ref{fig:mimic_factor_repeatability_by_configuration}.  (Shortened descriptive labels are used for readability; the full clinician-authored factor specifications are provided in the Supplemental materials)}
	\label{fig:factor_repeatability}
\end{figure}

Figure~\ref{fig:factor_repeatability} shows the mean pairwise agreement across five repeated generations for each of the 19 factor specifications. Colored markers represent estimates for each model-temperature combination, while black diamonds indicate pooled mean agreement. Horizontal lines represent the minimum-to-maximum range of the four combination-specific estimates, not confidence intervals. Factors are ordered by increasing pooled agreement. The figure illustrates both recurring factor-level repeatability patterns and variation across experimental setups.

Examination of model-temperature-specific estimates revealed patterns of factor-level repeatability (Figure 1). `Bilateral airspace opacities`, `Unilateral-only findings`, and `Ground-glass edema pattern` exhibited comparatively high agreement across the four model-temperature combinations. In contrast, `Consolidation-edema pattern`, `Explained by atelectasis alone`, and `Atelectasis with superimposed process` were among the specifications with lower pooled agreement. These differences indicate that factor-level repeatability was not uniform across the specification set.

The degree of variation across model-temperature combinations also differed by specification. `Explained by effusion alone`, `Explained by atelectasis alone`, and `Atelectasis with superimposed process`, for example, exhibited relatively wide ranges of agreement, whereas other specifications showed considerably narrower ranges. Thus, pooled agreement and variation across model-temperature combinations captured distinct aspects of repeatability: specifications with similar pooled agreement could differ in their sensitivity to model and temperature settings.

Together, these findings demonstrate that factor-level repeatability was heterogeneous, with specifications differing both in their overall level of agreement and in the extent to which agreement varied across model-temperature combinations. These patterns identify candidate specifications for closer examination but do not independently establish clinical correctness or specification validity.

\subsection{Chance-corrected agreement and response prevalence}

The factor-level heterogeneity observed in the earlier analyses was further examined using Fleiss' $\kappa$ and Gwet's AC1 (Table~\ref{tab:chance_corrected_agreement}). Both coefficients were calculated separately for each factor within each model-temperature combination, with the four estimates subsequently averaged for descriptive comparison. All 19 factors contributed valid estimates from all four combinations.

\begin{table}[htbp]
\centering
\caption{Factor-level observed and chance-corrected agreement for the primary cohort. Results for the external MIMIC-CXR cohort are in Supplemental Table~\ref{tab:mimic_chance_corrected_agreement}. (The clinician-authored factor specifications are provided in full in the supplementary material; shortened descriptive labels are used in the table for readability)}
  \label{tab:chance_corrected_agreement}
\resizebox{\textwidth}{!}{%
\begin{tabular}{@{}llll@{}}
\toprule
Factor                                  & Mean pairwise agreement & Mean Fleiss kappa & Mean Gwet AC1 \\ \midrule
Bilateral airspace opacities            & 0.930                   & 0.654             & 0.920         \\
Unilateral-only findings                & 0.925                   & 0.474             & 0.918         \\
Lower-lobe opacities                    & 0.882                   & 0.758             & 0.844         \\
Purely vascular pattern                 & 0.837                   & 0.324             & 0.805         \\
Ground-glass edema pattern              & 0.844                   & 0.704             & 0.788         \\
Explained by effusion alone             & 0.825                   & 0.403             & 0.785         \\
Middle-lobe opacities                   & 0.817                   & 0.543             & 0.768         \\
Explained by nodules alone              & 0.802                   & 0.336             & 0.765         \\
Purely interstitial pattern             & 0.805                   & 0.512             & 0.748         \\
Basilar-only opacities                  & 0.803                   & 0.575             & 0.743         \\
Multifocal patchy bilateral infiltrates & 0.807                   & 0.605             & 0.737         \\
Basilar and non-basilar opacities       & 0.798                   & 0.640             & 0.720         \\
Perihilar opacities                     & 0.786                   & 0.569             & 0.716         \\
Explained by atelectasis alone          & 0.773                   & 0.430             & 0.710         \\
Bilateral aspiration pneumonia          & 0.765                   & 0.483             & 0.696         \\
Bilateral pneumonia                     & 0.784                   & 0.648             & 0.689         \\
Upper-lobe opacities                    & 0.769                   & 0.596             & 0.677         \\
Atelectasis with superimposed process   & 0.770                   & 0.601             & 0.674         \\
Consolidation-edema pattern             & 0.672                   & 0.460             & 0.527         \\ \bottomrule
\end{tabular}%
}
\begin{minipage}{0.9\textwidth}
    \small
    \textit{Note: Mean pairwise agreement, Fleiss' $\kappa$, and Gwet's AC1 are presented for the 19 factor specifications. Agreement statistics were calculated separately within each model-temperature combination using five repeated generations per report-factor pair. Reported factor-level values are arithmetic means of the four combinations. All factors contributed four valid estimates for each chance-corrected coefficient. Factors are ordered by mean Gwet's AC1 for descriptive presentation. Agreement statistics characterize repeatability and do not establish clinical correctness or specification validity.}
  \end{minipage}
\end{table}

Mean Gwet's AC1 ranged from 0.527 to 0.920, while mean Fleiss' $\kappa$ ranged from 0.324 to 0.758. The broader pattern observed in the descriptive analyses was generally retained under AC1. The `Bilateral airspace opacities` factor exhibited mean pairwise agreement of 0.930 and mean AC1 of 0.920, while the `Unilateral-only findings` factor exhibited corresponding values of 0.925 and 0.918. The factor assessing `Consolidation-edema pattern` remained at the lower end of the observed-agreement and AC1 distributions, with values of 0.672 and 0.527, respectively.

However, the relationship between observed agreement and Fleiss' $\kappa$ differed substantially for some factors. The `Unilateral-only findings` factor exhibited mean pairwise agreement of 0.925 and mean AC1 of 0.918, compared with mean $\kappa$ of 0.474. As shown in Table~\ref{tab:pooled_factor_repeatability}, CONTRADICTED accounted for 91.9\% of its individual responses. Similarly, the `Purely vascular pattern` factor exhibited mean pairwise agreement of 0.837 and mean AC1 of 0.805, compared with mean $\kappa$ of 0.324; CONTRADICTED accounted for 85.1\% of its responses. These differences are consistent with the sensitivity of Fleiss' $\kappa$ to highly imbalanced marginal response distributions.

Conversely, the `Lower-lobe opacities` factor exhibited mean $\kappa$ of 0.758 despite lower observed agreement (0.882) than the `Bilateral airspace opacities` and `Unilateral-only findings` factors. Thus, the relative ordering of factors differed across agreement statistics, reflecting differences in their expected-agreement formulations rather than a uniform ordering of factor repeatability.

Taken together, these results extend our findings by demonstrating that observed repeatability and chance-corrected agreement provide complementary, but not interchangeable, descriptions of repeated LLM interpretations. The discrepancies between $\kappa$ and AC1 were particularly relevant for specifications with concentrated response distributions. Accordingly, agreement coefficients were interpreted alongside unanimity, pairwise agreement, entropy, and marginal response frequencies, rather than as standalone indicators of specification validity or clinical correctness. 

\begin{figure}[htbp]
	\centering
	\includegraphics[width=1\textwidth]{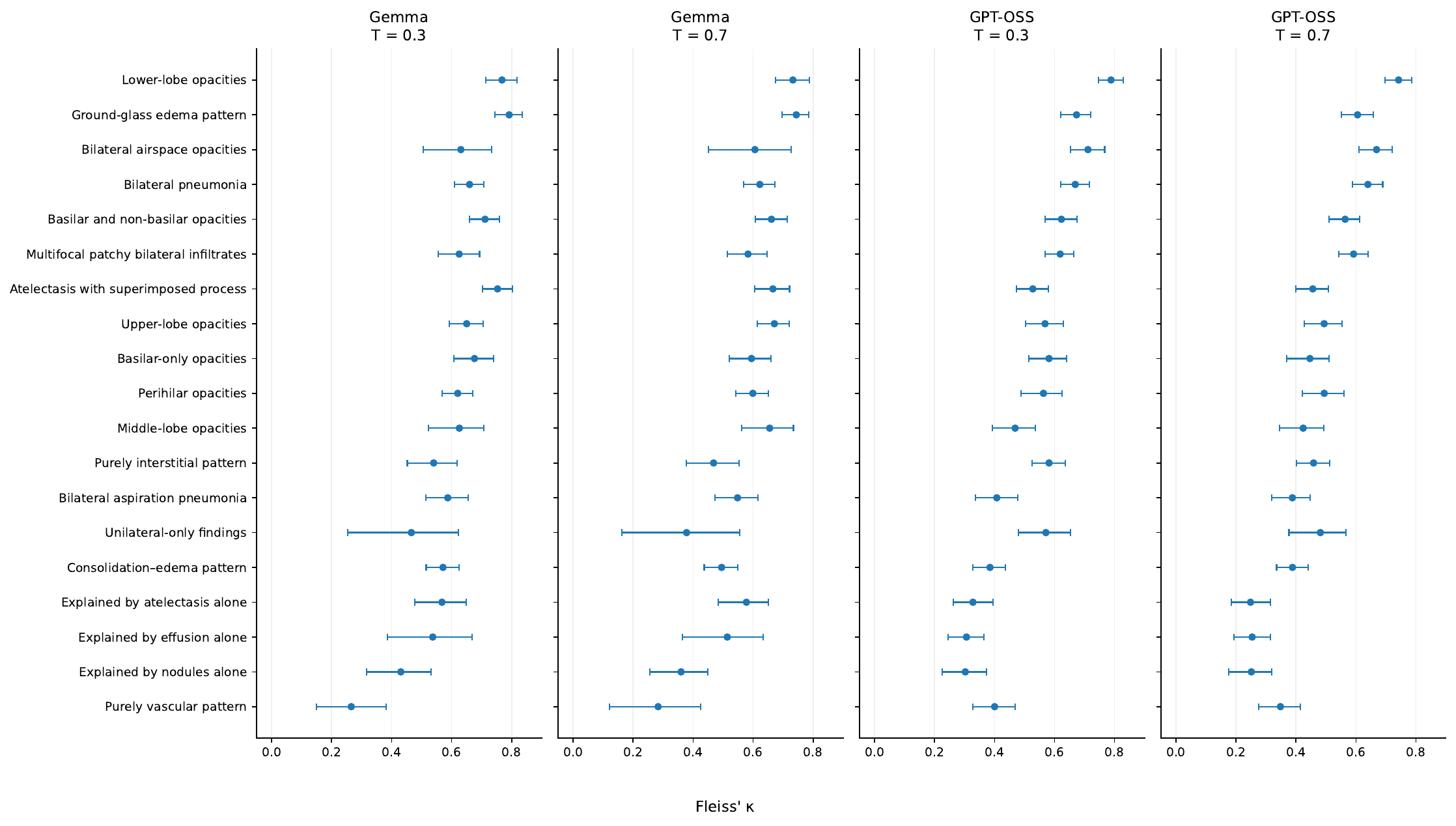}
    \caption{Factor-level chance-corrected repeatability for the primary cohort. Factor-level plot for the external MIMIC-CXR cohort is in Supplemental Figure~\ref{fig:mimic_factor_kappa_bootstrap} (Shortened descriptive labels are used for readability; the full clinician-authored factor specifications are provided in the Supplemental materials)}
	\label{fig:factor_reliability_bootstrap_kappa}
\end{figure}

Because the values in Table~\ref{tab:chance_corrected_agreement} summarize coefficients across the four model-temperature combinations, Fleiss' $\kappa$ estimates and their uncertainty were also examined separately for each combination (Figure~\ref{fig:factor_reliability_bootstrap_kappa}). 

Points show Fleiss' $\kappa$ for each factor specification within each model-temperature combination; error bars show 95\% confidence intervals obtained from 2,000 report-level bootstrap resamples. Factors are shown in a common order based on mean Fleiss' $\kappa$ across the four combinations. Bootstrap resampling was performed at the report level, preserving the five repeated generations within each report-factor evaluation.

We observe that factor-level Fleiss' $\kappa$ varied substantially across specifications and model-temperature combinations. Bootstrap confidence intervals also varied in width across factors and combinations. Despite variation in $\kappa$ magnitude, the factor-level profiles retained broad qualitative structure across model-temperature combinations, with some specifications consistently exhibiting higher or lower chance-corrected agreement. These estimates were interpreted alongside observed agreement and marginal response prevalence rather than as standalone measures of specification quality.

\begin{figure}[ht]
	\centering
	\includegraphics[width=1\textwidth]{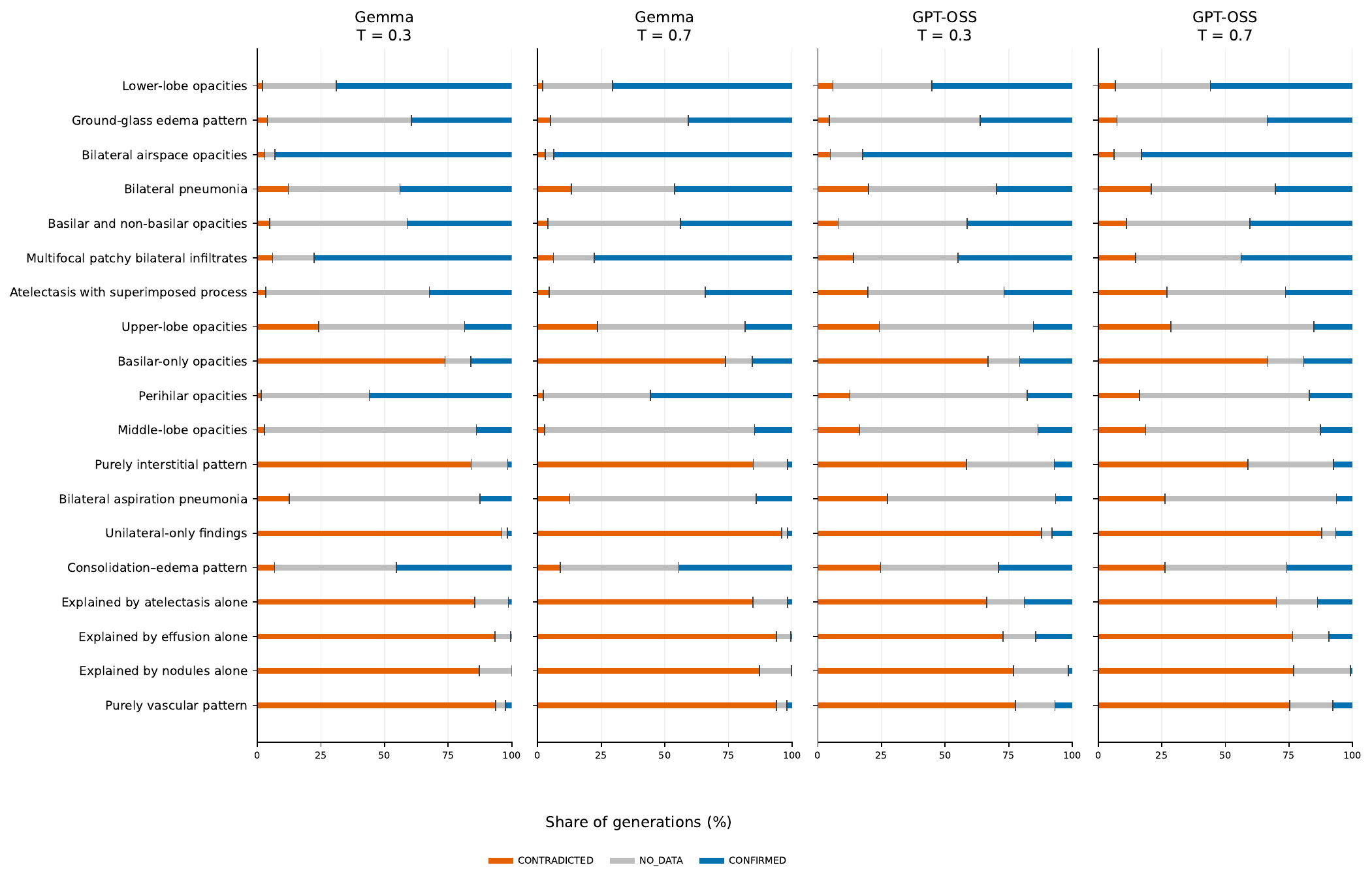}
    \caption{Marginal response composition across factor specifications and model-temperature combinations for the primary cohort. Corresponding plot for the external MIMIC-CXR cohort is in Supplemental Figure~\ref{fig:mimic_factor_response_composition} (Shortened descriptive labels are used for readability; the full clinician-authored factor specifications are provided in the Supplemental materials)}
	\label{fig:factor_response_composition}
\end{figure}

Marginal response distributions also varied markedly across factor specifications as demonstrated in Figure~\ref{fig:factor_response_composition}). In this figure, colored segments show the proportion of repeated generations classified as CONTRADICTED, NO DATA, or CONFIRMED for each factor specification within each model-temperature combination. Vertical ticks mark transitions between response categories. Factors are displayed in the same order as Figure~\ref{fig:factor_reliability_bootstrap_kappa} to facilitate comparison between marginal response distributions and factor-level Fleiss' $\kappa$ 

Some specifications produced strongly concentrated response distributions, whereas others yielded substantial representation of two or all three response categories. Response composition was not invariant across model-temperature combinations, we observed that for several specifications, the relative frequencies of CONTRADICTED, NO DATA, and CONFIRMED shifted across model-temperature combinations. These differences provide important context for variation in Fleiss' $\kappa$, because chance-corrected agreement depends on both observed concordance and marginal category prevalence.

\subsection{Temperature robustness of factor-level repeatability}

Given the variation across model-temperature settings observed in the preceding analyses, we next examined whether factor-level repeatability patterns were preserved across generation temperatures within each model (Table~\ref{tab:temperature_robustness}). We observed that the relative ordering of the 19 factors was largely preserved across temperatures. Spearman correlations for mean pairwise agreement were 0.972 for Gemma and 0.883 for GPT-OSS. Corresponding correlations for unanimity were 0.946 and 0.932, respectively. Normalized entropy exhibited similarly high correlations (0.967 and 0.888).

\begin{table}[htbp]
\centering
\caption{Temperature robustness of factor-level repeatability across the 19 factor specifications for the primary cohort. Temperature robustness results for the external MIMIC-CXR cohort are in Supplemental Table~\ref{tab:mimic_temperature_robustness}}
  \label{tab:temperature_robustness}
\begin{tabular}{@{}llllll@{}}
\toprule
Model       & Metric                  & Mean at 0.3 & Mean at 0.7 & Mean $\Delta$ & Spearman's $\rho$ \\ \midrule
Gemma4-E4B  & Mean pairwise agreement & 0.870       & 0.854       & -0.016        & 0.972             \\
Gemma4-E4B  & Unanimity (\%)          & 73.227      & 70.404      & -2.822        & 0.946             \\
Gemma4-E4B  & Mean normalized entropy & 0.142       & 0.159       & +0.017        & 0.967             \\
GPT OSS 20B & Mean pairwise agreement & 0.773       & 0.743       & -0.030        & 0.883             \\
GPT OSS 20B & Unanimity (\%)          & 55.130      & 49.390      & -5.740        & 0.932             \\
GPT OSS 20B & Mean normalized entropy & 0.248       & 0.280       & +0.032        & 0.888             \\ \bottomrule
\end{tabular}
\begin{minipage}{0.9\textwidth}
    \small
    \textit{Note: Temperature robustness was evaluated separately for each model across the 19 factor specifications. Mean values represent averages of the factor-level estimates at each temperature. Mean $/delta$ represents the average within-factor difference (temperature 0.7 minus temperature 0.3); unanimity differences are expressed in percentage points. Spearman's $/rho$ measures the correspondence in relative factor ordering between temperatures, not the statistical significance of the temperature-associated difference. Negative differences in agreement and unanimity indicate reduced repeatability at temperature 0.7, whereas positive differences in entropy indicate greater response variability. All metrics characterize repeated LLM interpretations rather than clinical correctness or specification validity.}
  \end{minipage}
  
\end{table}

Despite this preservation of relative ordering, repeatability generally decreased at the higher temperature. For Gemma, mean pairwise agreement declined from 0.870 to 0.854, while mean unanimity decreased from 73.23\% to 70.40\%. For GPT-OSS, mean pairwise agreement declined from 0.773 to 0.743, and mean unanimity decreased from 55.13\% to 49.39\%. Mean normalized entropy increased from 0.142 to 0.159 for Gemma and from 0.248 to 0.280 for GPT-OSS. Chance-corrected agreement estimates generally exhibited corresponding decreases.

Temperature-associated changes were not uniform across specifications. For example, the `Consolidation-edema pattern` factor, exhibited a reduction in mean pairwise agreement from 0.760 to 0.709 under Gemma, but little change under GPT-OSS (0.606 to 0.612). The factor assessing `Atelectasis with superimposed process`, exhibited reductions under both models (0.882 to 0.831 for Gemma; 0.715 to 0.651 for GPT-OSS).

Together, these findings indicate that factor-level repeatability patterns were broadly preserved across the two temperatures, while the magnitude of agreement remained dependent on model-temperature combination. The results extend the pooled and combination-specific analyses by distinguishing persistence in relative factor ordering from changes in absolute repeatability.

\subsection{Cross-cohort consistency and variation in factor-level repeatability}

We next examined whether the repeatability patterns observed in the primary ARDS-enriched cohort persisted in the independently sampled MIMIC-CXR cohort. Across all four model-temperature combinations, mean pairwise agreement and unanimity were lower in the external cohort (Table~\ref{tab:cross_cohort_repeatability}). Unanimity ranged from 42.9\% to 62.4\% in MIMIC-CXR, compared with 49.4\% to 73.2\% in the primary cohort. The largest reductions were observed for Gemma, with unanimity decreasing by 10.8 and 11.3 percentage points at temperatures 0.3 and 0.7, respectively, compared with decreases of 3.0 and 6.5 percentage points for GPT-OSS. Mean pairwise agreement and normalized entropy showed corresponding patterns. Despite these differences in magnitude, Gemma exhibited higher observed agreement than GPT-OSS at both temperatures in both cohorts.

\begin{table}[htbp]
\centering
\caption{Cross-cohort comparison of overall repeatability and categorical disagreement across model-temperature combinations.}
\label{tab:cross_cohort_repeatability}

\resizebox{\textwidth}{!}{%
\begin{tabular}{@{}lllcccc@{}}
\toprule
Model & Temperature & Cohort &
Unanimity (\%) &
\begin{tabular}[c]{@{}c@{}}Mean pairwise\\agreement\end{tabular} &
\begin{tabular}[c]{@{}c@{}}Mean normalized\\entropy\end{tabular} &
\begin{tabular}[c]{@{}c@{}}CON-ND among\\disagreements (\%)\end{tabular} \\
\midrule
Gemma-4-E4B & 0.3 & Primary & 73.2 & 0.870 & 0.142 & 48.6 \\
             &     & MIMIC-CXR & 62.4 & 0.811 & 0.205 & 71.4 \\
\addlinespace
Gemma-4-E4B & 0.7 & Primary & 70.4 & 0.854 & 0.159 & 45.9 \\
             &     & MIMIC-CXR & 59.1 & 0.796 & 0.221 & 70.1 \\
\midrule
GPT OSS 20B & 0.3 & Primary & 55.1 & 0.773 & 0.248 & 63.1 \\
             &     & MIMIC-CXR & 52.1 & 0.759 & 0.262 & 77.6 \\
\addlinespace
GPT OSS 20B & 0.7 & Primary & 49.4 & 0.743 & 0.280 & 66.7 \\
             &     & MIMIC-CXR & 42.9 & 0.709 & 0.317 & 77.2 \\
\bottomrule
\end{tabular}%
}

\begin{minipage}{0.95\textwidth}
\small
\textit{Note:} The primary ARDS-enriched cohort comprised 276 reports (5,244 report-factor pairs per configuration), and the external MIMIC-CXR cohort comprised 250 reports (4,750 report-factor pairs per configuration). Five independent generations were obtained per report-factor pair. Unanimity indicates identical categorical responses across all five generations. CON-ND denotes disagreement involving only CONTRADICTED and NO DATA, expressed as a percentage of non-unanimous report-factor pairs. All other reported metrics summarize all report-factor pairs within each configuration. Comparisons are descriptive and do not establish clinical correctness or specification validity.
\end{minipage}
\end{table}

The categorical composition of disagreement also differed between cohorts. Disagreement exclusively involving CONTRADICTED and NO DATA was the most frequent non-unanimous response pattern across all four model-temperature combinations in both cohorts, accounting for 45.9-66.7\% of non-unanimous evaluations in the primary cohort and 70.1-77.6\% in MIMIC-CXR (Table~\ref{tab:cross_cohort_repeatability}). The increase was particularly pronounced for Gemma, for which the proportion of disagreements involving these two categories rose from 48.6\% to 71.4\% at temperature 0.3 and from 45.9\% to 70.1\% at temperature 0.7. In contrast, disagreement exclusively between CONFIRMED and CONTRADICTED remained relatively uncommon in both cohorts. The full distributions of five-generation response-count patterns and categorical disagreement types for the external cohort are provided in Supplementary Tables~\ref{tab:mimic_disagreement_patterns} and~\ref{tab:mimic_response_patterns}, respectively.

\begin{figure}[htbp]
    \centering
    \includegraphics[width=\textwidth]{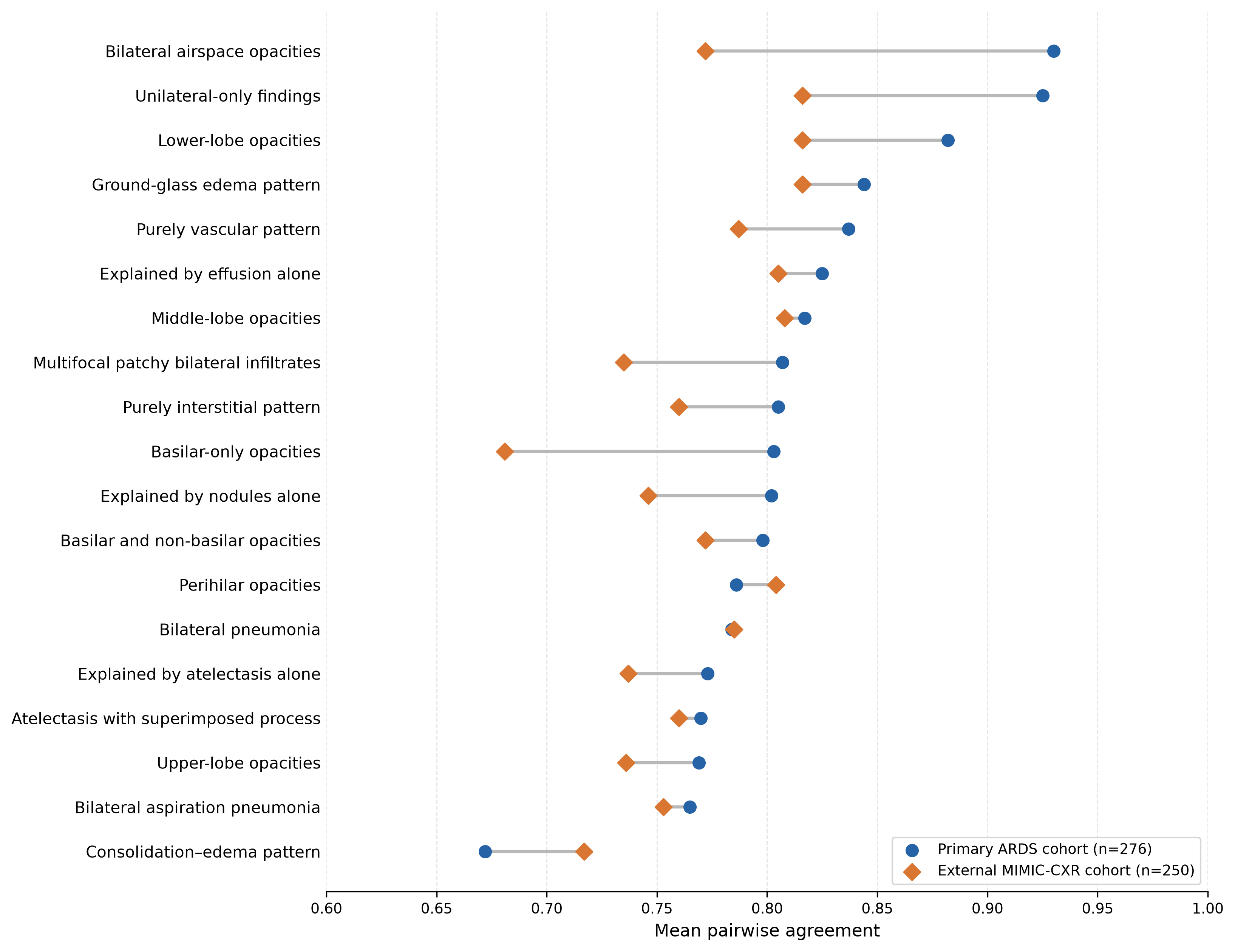}
    \caption{Cross-cohort comparison of factor-level repeatability. Pooled mean pairwise agreement is shown for each of the 19 clinician-authored factor specifications in the primary ARDS-enriched cohort ($n=276$) and external MIMIC-CXR cohort ($n=250$). Estimates were computed separately for each model-temperature combination and averaged across the four combinations within each cohort. Connected markers indicate corresponding factor-level estimates across cohorts, rather than confidence intervals. Factors are ordered by decreasing agreement in the primary cohort. Full factor specifications are provided in
    Supplementary Table~\ref{tab:factor_mapping}.}
    \label{fig:cross_cohort_factor_agreement}
\end{figure}

At the factor level, pooled mean pairwise agreement was lower in the exernal MIMIC-CXR cohort for 16 of the 19 factor specifications, with a mean cross-cohort difference of -0.042 (Figure~\ref{fig:cross_cohort_factor_agreement}).

Cross-cohort changes in chance-corrected agreement did not consistently parallel changes in observed pairwise agreement. For example, the `Purely vascular pattern` specification exhibited lower mean pairwise agreement in MIMIC-CXR than in the primary cohort (0.787 versus 0.837), while mean Fleiss' $\kappa$ increased from 0.324 to 0.659. Similarly, `Unilateral-only findings` exhibited a reduction in pairwise agreement from 0.925 to 0.816, accompanied by an increase in $\kappa$ from 0.474 to 0.670. Marginal response distributions also differed between cohorts. For `Purely vascular pattern`, CONTRADICTED accounted for 85.1\% of generations in the primary cohort compared with 46.6\% in MIMIC-CXR, with corresponding increases in the proportions of NO DATA and CONFIRMED responses. These findings illustrate that cross-cohort differences in chance-corrected agreement must be interpreted alongside observed agreement and marginal category prevalence. Complete factor-level agreement estimates, bootstrap confidence intervals, and marginal response distributions for MIMIC-CXR are provided in Supplementary Table~\ref{tab:mimic_chance_corrected_agreement}, Supplementary Figure~\ref{fig:mimic_factor_kappa_bootstrap}, and Supplementary Figure~\ref{fig:mimic_factor_response_composition}, respectively.

Temperature-associated changes in repeatability followed similar directions across cohorts, although their magnitudes differed. Increasing temperature from 0.3 to 0.7 was associated with lower mean pairwise agreement and unanimity, and higher normalized entropy, for both models in both cohorts (Table~\ref{tab:temperature_robustness}; Supplementary Table~\ref{tab:mimic_temperature_robustness}). In the primary cohort, mean pairwise agreement decreased by 0.016 for Gemma and 0.030 for GPT-OSS, compared with decreases of 0.015 and 0.050, respectively, in MIMIC-CXR. Unanimity decreased by 2.82 and 5.74 percentage points in the primary cohort, compared with 3.24 and 9.20 percentage points in MIMIC-CXR. Despite these changes in absolute repeatability, relative factor rankings remained broadly preserved across temperatures. Spearman's $\rho$ for mean pairwise agreement was 0.972 for Gemma and 0.883 for GPT-OSS in the primary cohort, compared with 0.933 and 0.882 in MIMIC-CXR. Thus, the two cohorts exhibited similar directional temperature-associated patterns, with larger reductions in repeatability for GPT-OSS in the external cohort.

\section{Discussion}

This study presents a label-free framework for auditing the interpretive repeatability of clinician-authored factor specifications within an LLM-based clinical workflow. Using 19 radiographic factors relevant to ARDS identification, we examined how consistently two language models assigned categorical interpretations to identical report-specification pairs across repeated generations and temperature conditions, and whether observed patterns persisted in a separately sampled external ICU radiology-report cohort. The findings demonstrate substantial heterogeneity in factor-level repeatability, distinct categorical patterns of disagreement, and differences in agreement across models, inference settings, and report populations. They further illustrate that observed and chance-corrected agreement can characterize the same specification differently, particularly when marginal response distributions vary. Taken together, these findings support the use of repeated-generation analysis as a screening approach for identifying potential interpretive vulnerabilities within a clinical LLM system, while emphasizing that repeatability alone cannot establish specification quality, clinical correctness, or the causes of observed instability.

\subsubsection*{Factor-level heterogeneity in repeatability}

Repeatability was not uniform across the 19 specifications. Some factors exhibited consistently high agreement across model-temperature combinations, whereas others produced substantially greater response dispersion. These findings demonstrate the value of evaluating specifications individually rather than relying exclusively on aggregate agreement across a factor set. An overall repeatability estimate can obscure factors that are interpreted consistently, factors that produce frequent disagreement, and factors whose repeatability varies with the inference configuration. Factor-level analysis makes these differences visible and provides a basis for identifying specifications that warrant closer examination under the evaluated conditions.

However, the observed patterns do not establish why a particular specification produces variable responses. Differences may reflect the wording or conceptual structure of the specification, ambiguity or incomplete information in the source report, model-specific interpretation, or interactions among these elements. The present design did not systematically vary or isolate characteristics of the factor specifications and therefore cannot determine whether particular linguistic or conceptual features contribute to lower repeatability. Consequently, the findings identify variation in interpretation within the evaluated workflow rather than demonstrating that particular specifications are inherently weak or that their wording causes instability.

\subsubsection*{The nature of disagreement}

The categorical composition of repeated responses provided information beyond the frequency of agreement alone. Across both cohorts, disagreement frequently involved NO DATA and one of the substantive response categories, rather than direct disagreement between CONFIRMED and CONTRADICTED. This pattern was particularly prominent in the external MIMIC-CXR cohort, where CONTRADICTED-NO DATA disagreements constituted a greater proportion of non-unanimous evaluations. Such patterns distinguish variability in whether sufficient evidence is identified to resolve a factor from variability involving opposing substantive interpretations. NO DATA was explicitly defined as a valid response indicating insufficient information, rather than a missing or failed generation. Its frequency therefore forms part of the observed interpretation pattern. A high NO DATA proportion does not, by itself, demonstrate a defective specification or an erroneous model response; the source report may genuinely lack the information needed to resolve the factor. Likewise, variation between NO DATA and a substantive category cannot be attributed to specification ambiguity without further examination of the source text and individual responses.

Characterizing disagreement by response composition complements aggregate agreement statistics and can help prioritize subsequent investigation. In particular, distinguishing disagreements involving evidence sufficiency from opposing categorical interpretations may inform how individual report-specification pairs are examined during an audit. These patterns provide a basis for identifying where interpretation varies, but do not independently establish whether that variation arises from specification wording, source-report characteristics, or model behavior.

\subsubsection*{Interpreting observed and chance-corrected agreement}

The combination of observed agreement, normalized entropy, Fleiss' $\kappa$, Gwet's AC1, and marginal response distributions provided complementary perspectives on interpretive repeatability. Observed agreement characterizes the consistency of categorical responses, while entropy quantifies their dispersion. Chance-corrected coefficients additionally account for expected agreement under their respective statistical formulations. Examining these measures together allows factor-level repeatability to be characterized without relying on any single agreement statistic as a proxy for specification quality.

The importance of this distinction was particularly evident in the cross-cohort comparison. For example, the Purely vascular pattern specification exhibited lower mean pairwise agreement in MIMIC-CXR than in the primary cohort (0.787 versus 0.837), yet mean Fleiss' $\kappa$ increased from 0.324 to 0.659. Similarly, Unilateral-only findings exhibited a reduction in observed agreement from 0.925 to 0.816, accompanied by an increase in $\kappa$ from 0.474 to 0.670. These differences occurred despite the specifications and experimental configurations remaining unchanged. Marginal response distributions also differed across cohorts, with CONTRADICTED accounting for 85.1\% of responses for Purely vascular pattern in the primary cohort compared with 46.6\% in MIMIC-CXR. These observations are consistent with the sensitivity of Fleiss' $\kappa$ to category prevalence and demonstrate that changes in chance-corrected agreement do not necessarily correspond to changes in observed repeatability.

These findings have direct implications for specification auditing. A low $\kappa$ value does not necessarily indicate frequent observed disagreement, nor does it establish that a specification is poorly formulated. Conversely, high observed agreement or a high chance-corrected coefficient cannot establish that the model's interpretations are clinically correct or that the specification adequately represents the intended clinical construct. Agreement measures are therefore most informative when interpreted together with response distributions and the conditions under which they were obtained, rather than reduced to a single quality score or used independently to classify specifications as reliable or unreliable.

\subsubsection*{Context dependence of specification repeatability}

The external MIMIC-CXR evaluation provides further evidence that interpretive repeatability is dependent on the conditions under which specifications are evaluated. Although the same 19 specifications, language models, temperature settings, and repeated-generation protocol were used in both cohorts, factor-level agreement was not uniformly preserved. Most specifications exhibited lower observed agreement in the external cohort, while others showed relatively little change or higher agreement. These findings suggest that repeatability estimates obtained from one report population cannot be assumed to characterize the behavior of the same specifications in another.

This variation has important implications for how specification quality is assessed. A specification that exhibits high repeatability in one evaluation population may demonstrate substantially different behavior when applied to another, even without changes to its wording or inference configuration. Differences in clinical case mix, reporting conventions, the prevalence of particular findings, or the availability and ambiguity of information in the source reports may contribute to these patterns. However, the present study did not isolate these characteristics, and the observed differences cannot be attributed to any single mechanism. The findings therefore support interpreting repeatability as a context-dependent property of the implemented report-specification-model workflow, rather than as an inherent characteristic of the specification alone.

For specification auditing, this distinction argues against assigning universal labels of reliability or weakness based on agreement estimates obtained from a single evaluation setting. Instead, repeatability should be assessed under conditions relevant to the intended application, with consideration of the source-report population, model, and inference configuration. When these conditions change, previously obtained repeatability estimates may no longer adequately characterize system behavior. The framework consequently provides a means of generating context-specific audit evidence and identifying specifications that warrant further examination, rather than establishing a fixed ranking of specification quality that can be generalized across settings.

\subsubsection*{Robustness across model-temperature combinations}

Factor-level repeatability varied across model-temperature combinations in both cohorts, although recurring patterns were evident for several specifications. Increasing temperature from 0.3 to 0.7 was associated with lower mean agreement and higher response entropy for both models in both cohorts, while the relative ordering of factors was largely preserved. The magnitude of these changes differed by model and report population, with GPT-OSS exhibiting larger temperature-associated reductions in repeatability in the external MIMIC-CXR cohort. These findings distinguish relative stability in factor rankings from stability in the absolute magnitude of repeatability estimates.

For specification auditing, preservation of relative rankings across inference configurations should not be interpreted as evidence that the corresponding specifications exhibit invariant repeatability. A specification may remain among the more repeatable factors within a particular set while its absolute agreement changes under different inference conditions. Accordingly, audit findings should be interpreted in relation to the model and generation settings under which they were obtained, rather than assumed to transfer unchanged across configurations.

\subsubsection*{Methodological implications for prompt specification auditing}

The proposed framework treats repeated categorical interpretation as an observable property of a specification operating within a defined LLM workflow. By preserving individual factor specifications as units of analysis, it supports examination of both aggregate repeatability and heterogeneity across specifications, models, inference configurations, and source-report populations. The inclusion of disagreement composition, marginal response distributions, and complementary agreement statistics provides a more informative characterization of interpretive stability than reliance on a single measure of agreement. Importantly, the framework does not assign specifications an intrinsic quality score; instead, it generates context-specific evidence about how reproducibly they are interpreted under the conditions evaluated.

These findings are relevant to the broader problem of systems frailty in LLM-based clinical tools. We use this concept to describe vulnerabilities in system behavior that may arise through interactions among specifications, source inputs, models, and inference configurations, including vulnerabilities that may be obscured by aggregate measures or evaluations conducted under limited conditions. Interpretive instability is one observable manifestation of such frailty. A workflow may consistently generate structurally valid categorical outputs while exhibiting substantial variation in how identical report-specification pairs are interpreted across repeated executions. Moreover, a specification that appears highly repeatable in one evaluation context may exhibit different behavior in another. The present framework makes these patterns observable without requiring outcome labels, although it does not directly measure their downstream clinical consequences or establish that every instance of disagreement represents a system failure.

The role of repeatability auditing should therefore be distinguished from determining the causes of instability or evaluating proposed corrective actions. An initial audit can identify specifications or report-specification combinations that warrant closer examination and characterize the conditions under which variability occurs. Establishing whether that variability arises from specification wording, linguistic features such as negation, insufficient or ambiguous source evidence, model behavior, or interactions among these elements requires targeted investigation. Similarly, modifying a specification should not be assumed to improve its quality solely because repeatability increases. Proposed revisions require evaluation of whether the intended clinical meaning has been preserved, whether interpretation becomes more reproducible, and whether the resulting outputs are clinically correct. These are distinct questions that cannot be resolved through repeated-generation agreement alone.

This distinction has practical implications for the development and governance of LLM-based clinical workflows. Rather than treating low agreement as sufficient evidence that a specification is defective, the framework provides a means of prioritizing further review and generating an auditable record of interpretive behavior under specified evaluation conditions. Repeatability assessments may also be relevant when systems undergo changes in model, inference configuration, specification wording, or the population of texts being processed. Although demonstrated here using radiographic factors for ARDS identification, the approach may be applicable to other tasks in which complex criteria are decomposed into natural-language specifications for structured LLM interpretation. Its broader applicability, however, requires evaluation in additional tasks and settings.

These findings motivate a conceptual representation of measured interpretive repeatability as a function of the factor specification, language model, inference temperature, source-data distribution, and other inference configuration choices:

\begin{equation}
R_g = f(S,M,T,D,C)
\label{eq:contextual_repeatability}
\end{equation}

where \(R_g\) denotes repeatability characterized by measure \(g\); \(S\) represents the specification; \(M\) the language model; \(T\) the inference temperature; \(D\) the source-data distribution; and \(C\) other relevant inference configuration choices. This relationship is conceptual rather than an estimated statistical or causal model. It emphasizes that repeatability estimates are conditional on the evaluated workflow and measurement procedure, rather than intrinsic properties of specification wording alone. Although the present study examines variation across specifications, models, temperatures, and report populations, it does not isolate the independent contributions or interactions of these components.

\subsubsection*{Strengths and limitations}

A primary strength of this study is its systematic, label-free repeated-generation design, which characterizes the interpretive repeatability of clinician-authored factor specifications under defined evaluation conditions. By examining 19 specifications across two language models, two temperature settings, and five repeated generations per report-specification pair, the framework captures both factor-level heterogeneity and variation across inference configurations. The use of complementary agreement statistics, normalized entropy, and categorical response distributions provides a more comprehensive characterization of repeatability than reliance on a single agreement coefficient. An additional strength is the evaluation in two independently sampled ICU radiology-report cohorts, which enabled examination of whether factor-level repeatability patterns observed in the primary cohort persisted in a separate report population. Together, these analyses demonstrate the utility of a structured, context-specific approach to auditing interpretive stability without requiring reference labels.

Several limitations should be considered. First, the framework measures interpretive repeatability rather than clinical correctness or specification validity. Consistent responses may nevertheless diverge from clinician interpretation, while variable responses may reflect genuine ambiguity or insufficient information in the source report. Second, although the inclusion of an external MIMIC-CXR cohort extends the evaluation beyond a single institutional population, both cohorts comprised ICU chest radiography reports evaluated against the same 19 ARDS-related specifications. Generalizability to other clinical tasks, document types, and specification sets remains unestablished. Furthermore, the external evaluation did not include clinician-adjudicated factor-level reference labels and should not be interpreted as external validation of clinical correctness. Third, only two language models, two temperature settings, and five repeated generations per report-specification pair were evaluated; other models, inference configurations, or sampling strategies may yield different repeatability patterns. Fourth, although differences were observed between report populations, the study did not isolate the contributions of clinical case mix, documentation practices, source-text characteristics, or other potential explanations for those differences. Finally, the study did not include controlled manipulation of specification wording or clinician adjudication of individual model interpretations. It therefore cannot establish the causes of observed instability, determine whether particular linguistic features contribute to disagreement, or demonstrate that revising a specification would improve interpretive correctness or preserve its intended clinical meaning.

\section{Conclusion}

We developed a reproducible, label-free framework for auditing the interpretive repeatability of domain expert-authored factor specifications within LLM-based workflows. Applied to 19 radiographic factors relevant to ARDS identification across two ICU report cohorts, two language models, and two inference temperatures, the framework revealed heterogeneity in factor-level repeatability, distinct patterns of categorical disagreement, and differences between observed and chance-corrected agreement associated with response-category prevalence. Repeatability patterns also varied across report populations and inference configurations, demonstrating that estimates obtained under one set of evaluation conditions cannot be assumed to characterize the same specifications in another.

These findings illustrate one observable dimension of systems frailty in LLM-based workflows: the sensitivity of interpretive stability to the interaction of specifications, source data, models, and inference configurations. By combining repeated-generation analysis with complementary agreement measures and categorical response distributions, the framework provides a structured means of identifying interpretive instability and prioritizing specifications for further investigation, without treating agreement as evidence of clinical correctness or attributing instability to particular specification characteristics. More broadly, this approach may inform the evaluation and governance of LLM-based systems that operationalize complex criteria through natural-language specifications. Future work should incorporate expert-adjudicated interpretations, controlled specification revisions, and additional tasks, datasets, and models to examine the relationships among repeatability, interpretive validity, and the effectiveness of targeted interventions.

\section*{Data and code availability}

The primary data comprising 276 chest radiography reports from the Hospital of the University of Pennsylvania are not publicly available because they originate from institutional clinical records and are subject to applicable privacy and institutional data governance restrictions.

The external evaluation data comprising 250 chest radiography reports selected from MIMIC-CXR v2.1.0 and linked to MIMIC-IV are available through PhysioNet (https://physionet.org/) to credentialed researchers who complete the required training and agree to the applicable data use agreements. MIMIC-CXR v2.1.0 is available at https://doi.org/10.13026/4jqj-jw95.

The patient-level source reports and linked records used in this study are not redistributed by the authors. The cohort selection criteria and analytical procedures are described in the manuscript to support independent reproduction by appropriately authorized researchers.

Code will be made available in a public repository in a subsequent manuscript version. 

\section*{Funding}

This work received no specific funding from any public, commercial, or not-for-profit funding agency.

\section*{Competing Interests}

The authors declare no competing interests.

\newpage

\bibliographystyle{unsrtnat}
\bibliography{references}

@article{azzamValidationStudyAutomated2009,
	title = {Validation {Study} of an {Automated} {Electronic} {Acute} {Lung} {Injury} {Screening} {Tool}},
	volume = {16},
	issn = {1067-5027},
	doi = {10.1197/jamia.M3120},
	number = {4},
	urldate = {2026-09-02},
	journal = {Journal of the American Medical Informatics Association : JAMIA},
	author = {Azzam, Helen C. and Khalsa, Satjeet S. and Urbani, Richard and Shah, Chirag V. and Christie, Jason D. and Lanken, Paul N. and Fuchs, Barry D.},
	year = {2009},
	pages = {503--508},
}

@article{afsharComputablePhenotypeAcute2018,
	title = {A {Computable} {Phenotype} for {Acute} {Respiratory} {Distress} {Syndrome} {Using} {Natural} {Language} {Processing} and {Machine} {Learning}},
	volume = {2018},
	issn = {1942-597X},
	urldate = {2026-09-02},
	journal = {AMIA Annual Symposium Proceedings},
	author = {Afshar, Majid and Joyce, Cara and Oakey, Anthony and Formanek, Perry and Yang, Philip and Churpek, Matthew M. and Cooper, Richard S. and Zelisko, Susan and Price, Ron and Dligach, Dmitriy},
	month = dec,
	year = {2018},
	pages = {157--165},
}

@article{pathakRespBERTMultisiteValidation2025,
	title = {{RespBERT}: {A} multi-site validation of a {Natural} {Language} {Processing} algorithm, of {Radiology} {Notes} to {Identify} {Acute} {Respiratory} {Distress} {Syndrome} ({ARDS})},
	volume = {29},
	issn = {2168-2194},
	shorttitle = {{RespBERT}},
	doi = {10.1109/JBHI.2024.3502575},
	number = {2},
	urldate = {2026-09-02},
	journal = {IEEE journal of biomedical and health informatics},
	author = {Pathak, Ashwin and Marshall, Curtis and Davis, Carolyn and Yang, Philip and Kamaleswaran, Rishikesan},
	month = feb,
	year = {2025},
	pages = {1455--1463},
}

@inproceedings{mcinerneyCHiLLZeroshotCustom2023,
	address = {Singapore},
	title = {{CHiLL}: {Zero}-shot {Custom} {Interpretable} {Feature} {Extraction} from {Clinical} {Notes} with {Large} {Language} {Models}},
	shorttitle = {{CHiLL}},
	doi = {10.18653/v1/2023.findings-emnlp.568},
	urldate = {2026-09-02},
	booktitle = {Findings of the {Association} for {Computational} {Linguistics}: {EMNLP} 2023},
	publisher = {Association for Computational Linguistics},
	author = {McInerney, Denis and Young, Geoffrey and van de Meent, Jan-Willem and Wallace, Byron},
	editor = {Bouamor, Houda and Pino, Juan and Bali, Kalika},
	month = dec,
	year = {2023},
	pages = {8477--8494},
}

@article{huImprovingLargeLanguage2024,
	title = {Improving large language models for clinical named entity recognition via prompt engineering},
	volume = {31},
	issn = {1067-5027},
	doi = {10.1093/jamia/ocad259},
	number = {9},
	urldate = {2026-09-02},
	journal = {Journal of the American Medical Informatics Association : JAMIA},
	author = {Hu, Yan and Chen, Qingyu and Du, Jingcheng and Peng, Xueqing and Keloth, Vipina Kuttichi and Zuo, Xu and Zhou, Yujia and Li, Zehan and Jiang, Xiaoqian and Lu, Zhiyong and Roberts, Kirk and Xu, Hua},
	month = jan,
	year = {2024},
	pages = {1812--1820},
}

@article{huangCriticalAssessmentUsing2024,
	title = {A critical assessment of using {ChatGPT} for extracting structured data from clinical notes},
	volume = {7},
	copyright = {2024 The Author(s)},
	issn = {2398-6352},
	doi = {10.1038/s41746-024-01079-8},
	language = {en},
	number = {1},
	urldate = {2026-09-02},
	journal = {npj Digital Medicine},
	publisher = {Nature Publishing Group},
	author = {Huang, Jingwei and Yang, Donghan M. and Rong, Ruichen and Nezafati, Kuroush and Treager, Colin and Chi, Zhikai and Wang, Shidan and Cheng, Xian and Guo, Yujia and Klesse, Laura J. and Xiao, Guanghua and Peterson, Eric D. and Zhan, Xiaowei and Xie, Yang},
	month = may,
	year = {2024},
	pages = {106},
}

@article{heinIterativeRefinementGoal2025,
	title = {Iterative refinement and goal articulation to optimize large language models for clinical information extraction},
	volume = {8},
	issn = {2398-6352},
	doi = {10.1038/s41746-025-01686-z},
	urldate = {2026-09-02},
	journal = {NPJ Digital Medicine},
	author = {Hein, David and Christie, Alana and Holcomb, Michael and Xie, Bingqing and Jain, AJ and Vento, Joseph and Rakheja, Neil and Shakur, Ameer Hamza and Christley, Scott and Cowell, Lindsay G. and Brugarolas, James and Jamieson, Andrew R. and Kapur, Payal},
	month = may,
	year = {2025},
	pages = {301},
}

@article{sunEvaluatingReliabilityLarge2025,
	title = {Evaluating the reliability of large language models for clinical data extraction in bladder cancer prognosis},
	volume = {15},
	copyright = {2025 The Author(s)},
	issn = {2045-2322},
	doi = {10.1038/s41598-025-27593-7},
	language = {en},
	number = {1},
	urldate = {2026-09-02},
	journal = {Scientific Reports},
	publisher = {Nature Publishing Group},
	author = {Sun, Di and Hadjiiski, Lubomir and Bruno, Grace and Gormley, John and Chan, Heang-Ping and Caoili, Elaine M. and Cohan, Richard H. and Alva, Ajjai and Mihalcea, Rada and Zhou, Chuan and Gulani, Vikas},
	month = nov,
	year = {2025},
	pages = {43773},
}

@article{hsuExtractingClinicalGuideline2025,
	title = {Extracting {Clinical} {Guideline} {Information} {Using} {Two} {Large} {Language} {Models}: {Evaluation} {Study}},
	volume = {27},
	shorttitle = {Extracting {Clinical} {Guideline} {Information} {Using} {Two} {Large} {Language} {Models}},
	doi = {10.2196/73486},
	language = {EN},
	number = {1},
	urldate = {2026-09-02},
	journal = {Journal of Medical Internet Research},
	publisher = {JMIR Publications Inc., Toronto, Canada},
	author = {Hsu, Hsing-Yu and Chen, Lu-Wen and Hsu, Wan-Tseng and Hsieh, Yow-Wen and Chang, Shih-Sheng},
	month = sep,
	year = {2025},
	pages = {e73486},
}

@inproceedings{kothariWhenDomainExpert2026,
	series = {{AAAI}'26/{IAAI}'26/{EAAI}'26},
	title = {When the domain expert has no time and the {LLM} developer has no clinical expertise: real-world lessons from {LLM} co-design in a safety-net hospital},
	volume = {40},
	isbn = {978-1-57735-906-7},
	shorttitle = {When the domain expert has no time and the {LLM} developer has no clinical expertise},
	doi = {10.1609/aaai.v40i45.41219},
	urldate = {2026-09-02},
	booktitle = {Proceedings of the {Fortieth} {AAAI} {Conference} on {Artificial} {Intelligence} and {Thirty}-{Eighth} {Conference} on {Innovative} {Applications} of {Artificial} {Intelligence} and {Sixteenth} {Symposium} on {Educational} {Advances} in {Artificial} {Intelligence}},
	publisher = {AAAI Press},
	author = {Kothari, Avni and Vossler, Patrick and Digitale, Jean and Forouzannia, Mohammad and Rosenberg, Elise and Lee, Michele and Bryant, Jenneé and Molina, Melanie and Marks, James and Zier, Lucas and Feng, Jean},
	month = jun,
	year = {2026},
	pages = {38754--38762},
}

@inproceedings{ceballos-arroyoOpenClinicalLLMs2024,
	address = {Bangkok, Thailand},
	title = {Open ({Clinical}) {LLMs} are {Sensitive} to {Instruction} {Phrasings}},
	doi = {10.18653/v1/2024.bionlp-1.5},
	urldate = {2026-09-02},
	booktitle = {Proceedings of the 23rd {Workshop} on {Biomedical} {Natural} {Language} {Processing}},
	publisher = {Association for Computational Linguistics},
	author = {Ceballos-Arroyo, Alberto Mario and Munnangi, Monica and Sun, Jiuding and Zhang, Karen and McInerney, Jered and Wallace, Byron C. and Amir, Silvio},
	editor = {Demner-Fushman, Dina and Ananiadou, Sophia and Miwa, Makoto and Roberts, Kirk and Tsujii, Junichi},
	month = aug,
	year = {2024},
	pages = {50--71},
}

@inproceedings{chenPromptStabilityMatters2026,
	title = {Prompt {Stability} {Matters}: {Evaluating} and {Optimizing} {Auto}-{Generated} {Prompt} in {General}-{Purpose} {Systems}},
	issn = {2640-3498},
	shorttitle = {Prompt {Stability} {Matters}},
	url = {https://proceedings.mlr.press/v328/chen26b.html},
	language = {en},
	urldate = {2026-09-02},
	booktitle = {Third {Conference} on {Parsimony} and {Learning}},
	publisher = {PMLR},
	author = {Chen, Ke and Yu, Xucheng and Zhou, Yufei and Wang, Haohan},
	month = apr,
	year = {2026},
	pages = {360--374},
}

@article{liuReproducibilityRobustnessLarge2026,
	title = {Reproducibility and {Robustness} of {Large} {Language} {Models} for {Mobility} {Functional} {Status} {Extraction}},
	doi = {10.64898/2026.04.03.26350117},
	urldate = {2026-09-02},
	journal = {medRxiv},
	author = {Liu, Xingyi and Garg, Muskan and Jeon, Eunji and Jia, Heling and Sauver, Jennifer St. and Pagali, Sandeep R. and Sohn, Sunghwan},
	month = apr,
	year = {2026},
	pages = {2026.04.03.26350117},
}

@article{wangSelfConsistencyImprovesChain2023,
	title = {Self-{Consistency} {Improves} {Chain} of {Thought} {Reasoning} in {Language} {Models}},
	url = {https://research.google/pubs/self-consistency-improves-chain-of-thought-reasoning-in-language-models/},
	language = {en},
	urldate = {2026-09-02},
	author = {Wang, Xuezhi and Wei, Jason and Schuurmans, Dale and Le, Quoc V. and Chi, Ed H. and Narang, Sharan and Chowdhery, Aakanksha and Zhou, Denny},
	year = {2023},
}

@inproceedings{manakulSelfCheckGPTZeroResourceBlackBox2023,
	address = {Singapore},
	title = {{SelfCheckGPT}: {Zero}-{Resource} {Black}-{Box} {Hallucination} {Detection} for {Generative} {Large} {Language} {Models}},
	shorttitle = {{SelfCheckGPT}},
	doi = {10.18653/v1/2023.emnlp-main.557},
	urldate = {2026-09-02},
	booktitle = {Proceedings of the 2023 {Conference} on {Empirical} {Methods} in {Natural} {Language} {Processing}},
	publisher = {Association for Computational Linguistics},
	author = {Manakul, Potsawee and Liusie, Adian and Gales, Mark},
	editor = {Bouamor, Houda and Pino, Juan and Bali, Kalika},
	month = dec,
	year = {2023},
	pages = {9004--9017},
}

@inproceedings{zhangSAC3ReliableHallucination2023,
	address = {Singapore},
	title = {{SAC}{\textasciicircum}3: {Reliable} {Hallucination} {Detection} in {Black}-{Box} {Language} {Models} via {Semantic}-aware {Cross}-check {Consistency}},
	shorttitle = {{SAC}{\textasciicircum}3},
	doi = {10.18653/v1/2023.findings-emnlp.1032},
	urldate = {2026-09-02},
	booktitle = {Findings of the {Association} for {Computational} {Linguistics}: {EMNLP} 2023},
	publisher = {Association for Computational Linguistics},
	author = {Zhang, Jiaxin and Li, Zhuohang and Das, Kamalika and Malin, Bradley and Kumar, Sricharan},
	editor = {Bouamor, Houda and Pino, Juan and Bali, Kalika},
	month = dec,
	year = {2023},
	pages = {15445--15458},
}

@article{lucasReasoningLargeLanguage2024,
	title = {Reasoning with large language models for medical question answering},
	volume = {31},
	issn = {1067-5027},
	doi = {10.1093/jamia/ocae131},
	number = {9},
	urldate = {2026-09-02},
	journal = {Journal of the American Medical Informatics Association : JAMIA},
	author = {Lucas, Mary M and Yang, Justin and Pomeroy, Jon K and Yang, Christopher C},
	month = jul,
	year = {2024},
	pages = {1964--1975},
}

@article{koenigPerformanceAutomatedElectronic2011,
	title = {Performance of an automated electronic acute lung injury screening system in intensive care unit patients},
	volume = {39},
	issn = {1530-0293},
	doi = {10.1097/CCM.0b013e3181feb4a0},
	language = {eng},
	number = {1},
	journal = {Critical Care Medicine},
	author = {Koenig, Helen C. and Finkel, Barbara B. and Khalsa, Satjeet S. and Lanken, Paul N. and Prasad, Meeta and Urbani, Richard and Fuchs, Barry D.},
	month = jan,
	year = {2011},
	pages = {98--104},
}

@article{gwetComputingInterraterReliability2008,
	chapter = {British Journal of Mathematical and Statistical Psychology},
	title = {Computing inter‐rater reliability and its variance in the presence of high agreement},
	volume = {61},
	doi = {10.1348/000711006x126600},
	language = {en},
	number = {1},
	urldate = {2026-09-18},
	journal = {British Journal of Mathematical and Statistical Psychology},
	author = {Gwet, Kilem Li},
	month = may,
	year = {2008},
	pages = {29--48},
}

@techreport{wrightJSONSchema-2020-12,
	type = {Technical {Report}},
	title = {{JSON} {Schema}: {A} {Media} {Type} for {Describing} {JSON} {Documents}},
	url = {https://json-schema.org/draft/2020-12/json-schema-core.html},
	language = {en},
	institution = {JSON Schema},
	author = {Wright, Austin and Andrews, Henry and Hutton, Ben and Dennis, Greg},
	year = {2020},
}

@article{theardsdefinitiontaskforceAcuteRespiratoryDistress2012,
	title = {Acute {Respiratory} {Distress} {Syndrome}: {The} {Berlin} {Definition}},
	volume = {307},
	issn = {0098-7484},
	shorttitle = {Acute {Respiratory} {Distress} {Syndrome}},
	url = {https://doi.org/10.1001/jama.2012.5669},
	doi = {10.1001/jama.2012.5669},
	number = {23},
	urldate = {2026-10-02},
	journal = {JAMA},
	author = {{The ARDS Definition Task Force*}},
	month = jun,
	year = {2012},
	pages = {2526--2533},
}

@techreport{johnsonMIMICCXRDatabase2024,
	title = {{MIMIC}-{CXR} {Database}},
	url = {https://physionet.org/content/mimic-cxr/2.1.0/},
	doi = {10.13026/4jqj-jw95},
	language = {en},
	urldate = {2026-10-16},
	institution = {PhysioNet},
	author = {Johnson, Alistair and Pollard, Tom and Mark, Roger and Berkowitz, Seth and Horng, Steven},
	month = jul,
	year = {2024},
	doi = {10.13026/4jqj-jw95},
}

@article{johnsonMIMICCXRDeidentifiedPublicly2019,
	title = {{MIMIC}-{CXR}, a de-identified publicly available database of chest radiographs with free-text reports},
	volume = {6},
	copyright = {2019 The Author(s)},
	issn = {2052-4463},
	doi = {10.1038/s41597-019-0322-0},
	language = {en},
	number = {1},
	urldate = {2026-10-16},
	journal = {Scientific Data},
	publisher = {Nature Publishing Group},
	author = {Johnson, Alistair E. W. and Pollard, Tom J. and Berkowitz, Seth J. and Greenbaum, Nathaniel R. and Lungren, Matthew P. and Deng, Chih-ying and Mark, Roger G. and Horng, Steven},
	month = dec,
	year = {2019},
	pages = {317},
}

@techreport{johnsonMIMICIV2024,
	title = {{MIMIC}-{IV}},
	url = {https://physionet.org/content/mimiciv/3.1/},
	doi = {10.13026/kpb9-mt58},
	language = {en},
	urldate = {2026-10-16},
	institution = {PhysioNet},
	author = {Johnson, Alistair and Bulgarelli, Lucas and Pollard, Tom and Gow, Brian and Moody, Benjamin and Horng, Steven and Celi, Leo Anthony and Mark, Roger},
	month = oct,
	year = {2024},
	doi = {10.13026/kpb9-mt58},
}

@article{johnsonMIMICIVFreelyAccessible2023,
	title = {{MIMIC}-{IV}, a freely accessible electronic health record dataset},
	volume = {10},
	copyright = {2023 The Author(s)},
	issn = {2052-4463},
	doi = {10.1038/s41597-022-01899-x},
	language = {en},
	number = {1},
	urldate = {2026-10-16},
	journal = {Scientific Data},
	publisher = {Nature Publishing Group},
	author = {Johnson, Alistair E. W. and Bulgarelli, Lucas and Shen, Lu and Gayles, Alvin and Shammout, Ayad and Horng, Steven and Pollard, Tom J. and Hao, Sicheng and Moody, Benjamin and Gow, Brian and Lehman, Li-wei H. and Celi, Leo A. and Mark, Roger G.},
	month = jan,
	year = {2023},
	pages = {1},
}

% Supplement starts here
\clearpage

% reset supplementary page numbering
\setcounter{page}{1}
\renewcommand{\thepage}{S\arabic{page}}

% reset supplementary section numbering
\setcounter{section}{0}
\renewcommand{\thesection}{S\arabic{section}}

% reset supplementary table numbering
\setcounter{table}{0}
\renewcommand{\thetable}{S\arabic{table}}

% reset supplementary figure numbering
\setcounter{figure}{0}
\renewcommand{\thefigure}{S\arabic{figure}}

% unique hyperref anchors
\renewcommand{\theHtable}{S\arabic{table}}
\renewcommand{\theHfigure}{S\arabic{figure}}
\renewcommand{\theHsection}{supplement.\arabic{section}}

% Supplement files
\section{Factor name mapping}

\begin{table}[htbp]
\centering
\caption{Mapping of shortened factor labels to the full clinician-authored factor specifications.}
\label{tab:factor_mapping}
\resizebox{\textwidth}{!}{%
\begin{tabular}{@{}ll@{}}
\toprule
Shortened factor label                             & Full clinician-authored factor specification                                                  \\ \midrule
Bilateral airspace opacities            & Are bilateral airspace/alveolar opacities or infiltrates present?  \\
Unilateral-only findings                & Are findings unilateral only?                                      \\
Purely interstitial pattern             & Are there purely interstitial patterns without airspace opacities? \\
Purely vascular pattern                 & Are there purely vascular patterns without airspace opacities?     \\
Explained by effusion alone             & Are opacities fully explained by pleural effusions alone?          \\
Explained by atelectasis alone          & Are opacities fully explained by lung collapse/atelectasis alone?  \\
Explained by nodules alone              & Are opacities fully explained by nodules alone?                    \\
Atelectasis with superimposed process   & Is atelectasis present with superimposed aspiration or pneumonia?  \\
Ground-glass edema pattern              & Are ground-glass opacities consistent with pulmonary edema?        \\
Consolidation-edema pattern             & Is consolidation consistent with pulmonary edema?                  \\
Bilateral aspiration pneumonia          & Is there bilateral aspiration pneumonia?                           \\
Bilateral pneumonia                     & Is there bilateral pneumonia?                                      \\
Multifocal patchy bilateral infiltrates & Are there multifocal, patchy bilateral infiltrates?                \\
Basilar-only opacities                  & Are opacities described ONLY as basilar or bibasilar?              \\
Lower-lobe opacities                    & Are lower lobe infiltrates/opacities present?                      \\
Upper-lobe opacities                    & Are upper lobe infiltrates/opacities present?                      \\
Middle-lobe opacities                   & Are middle lobe infiltrates/opacities present?                     \\
Perihilar opacities                     & Are perihilar opacities present?                                   \\
Basilar and non-basilar opacities       & Are both basilar AND other non-basilar opacities present?          \\ \bottomrule
\end{tabular}%
}
\end{table}
\section{MIMIC-CXR cohort results}

\begin{table}[htbp]
\centering
\caption{Repeatability metrics across model-temperature
combinations in the external MIMIC-CXR cohort.}
\label{tab:mimic_repeatability_metrics}

\resizebox{\textwidth}{!}{%
\begin{tabular}{@{}llllllll@{}}
\toprule
Model & Temperature &
Unanimous rate (n) &
Modal tie rate (n) &
\begin{tabular}[c]{@{}l@{}}Mean pairwise\\agreement\end{tabular} &
\begin{tabular}[c]{@{}l@{}}Median pairwise\\agreement\end{tabular} &
\begin{tabular}[c]{@{}l@{}}Mean normalized\\entropy\end{tabular} &
\begin{tabular}[c]{@{}l@{}}Median normalized\\entropy\end{tabular} \\
\midrule
Gemma-4-E4B & 0.3 & 0.624 (2962) & 0.008 (37) &
0.811 & 1.0 & 0.205 & 0.000 \\
Gemma-4-E4B & 0.7 & 0.591 (2808) & 0.007 (31) &
0.796 & 1.0 & 0.221 & 0.000 \\
GPT OSS 20B & 0.3 & 0.521 (2476) & 0.011 (54) &
0.759 & 1.0 & 0.262 & 0.000 \\
GPT OSS 20B & 0.7 & 0.429 (2039) & 0.017 (83) &
0.709 & 0.6 & 0.317 & 0.455 \\
\bottomrule
\end{tabular}%
}

\begin{minipage}{0.95\textwidth}
\small
\textit{Note:} Each model-temperature combination included 250 reports evaluated against 19 factor
specifications, yielding 4,750 report-factor pairs. Five independent generations were obtained per pair. Unanimity indicates identical responses across all five generations. Modal ties indicate that no unique most frequent categorical response was observed. Pairwise agreement and normalized entropy summarize within-pair response consistency and dispersion, respectively.
\end{minipage}
\end{table}

\begin{table}[htbp]
\centering
\caption{Distribution of five-generation response-count
patterns in the external MIMIC-CXR cohort.}
\label{tab:mimic_disagreement_patterns}

\begin{tabular}{@{}lllll@{}}
\toprule
Pattern & Gemma, T=0.3 & Gemma, T=0.7 &
GPT OSS, T=0.3 & GPT OSS, T=0.7 \\
\midrule
2-2-1 & 37 (0.779\%) & 31 (0.653\%) &
54 (1.137\%) & 83 (1.747\%) \\

3-1-1 & 35 (0.737\%) & 51 (1.074\%) &
77 (1.621\%) & 124 (2.611\%) \\

3-2-0 & 789 (16.611\%) & 828 (17.432\%) &
942 (19.832\%) & 1127 (23.726\%) \\

4-1-0 & 927 (19.516\%) & 1032 (21.726\%) &
1201 (25.284\%) & 1377 (28.989\%) \\

5-0-0 & 2962 (62.358\%) & 2808 (59.116\%) &
2476 (52.126\%) & 2039 (42.926\%) \\
\bottomrule
\end{tabular}

\begin{minipage}{0.95\textwidth}
\small
\textit{Note:} Each model-temperature combination comprised 4,750 report-factor pairs (250 reports
$\times$ 19 specifications), with five independent generations per pair. Patterns indicate the counts of responses assigned to each of the three categorical values, sorted in descending order, irrespective of category identity. For example, 3-2-0 indicates three responses in one category,
two in another, and none in the third. The 5-0-0 pattern indicates complete unanimity, whereas 2-2-1 indicates a modal tie. Percentages use 4,750 as the denominator and may not sum to exactly 100\% because of rounding.
\end{minipage}
\end{table}

\begin{table}[htbp]
\centering
\caption{Distribution of categorical response patterns across five repeated generations by model and temperature in the external MIMIC-CXR cohort.}
\label{tab:mimic_response_patterns}

\begin{tabular}{@{}lllll@{}}
\toprule
Response pattern & Gemma, T=0.3 & Gemma, T=0.7 &
GPT OSS, T=0.3 & GPT OSS, T=0.7 \\
\midrule
Unanimous
& 2,962 (62.4\%) & 2,808 (59.1\%)
& 2,476 (52.1\%) & 2,039 (42.9\%) \\

CONFIRMED-CONTRADICTED
& 76 (1.6\%) & 86 (1.8\%)
& 163 (3.4\%) & 164 (3.5\%) \\

CONFIRMED-NO DATA
& 363 (7.6\%) & 412 (8.7\%)
& 216 (4.5\%) & 246 (5.2\%) \\

CONTRADICTED-NO DATA
& 1,277 (26.9\%) & 1,362 (28.7\%)
& 1,764 (37.1\%) & 2,094 (44.1\%) \\

All three categories
& 72 (1.5\%) & 82 (1.7\%)
& 131 (2.8\%) & 207 (4.4\%) \\
\bottomrule
\end{tabular}

\begin{minipage}{0.95\textwidth}
\small
\textit{Note:} Values represent the number and percentage of report-factor pairs. Each model-temperature combination comprised 250 reports and 19 factor specifications, yielding 4,750 report-factor pairs with five independent generations per pair. Categories are mutually exclusive.
Unanimous indicates five identical responses. The three two-category disagreement patterns indicate that only the specified categories occurred, irrespective of their relative frequencies. The final category indicates that all three response categories occurred among the five generations. Percentages use all 4,750 report-factor pairs as the denominator and may not sum to exactly 100\% because of rounding.
\end{minipage}
\end{table}

\begin{table}[htbp]
\centering
\caption{Pooled factor-level repeatability and marginal response distributions across the 19 clinician-authored specifications in the external MIMIC-CXR cohort.}
\label{tab:mimic_factor_repeatability}

\resizebox{\textwidth}{!}{%
\begin{tabular}{@{}lcccccc@{}}
\toprule
Factor specification &
Unanimous (\%) &
\begin{tabular}[c]{@{}c@{}}Mean pairwise\\agreement\end{tabular} &
\begin{tabular}[c]{@{}c@{}}Mean normalized\\entropy\end{tabular} &
CONTRADICTED (\%) &
NO DATA (\%) &
CONFIRMED (\%) \\
\midrule
Basilar-only opacities                  & 38.6 & 0.681 & 0.348 & 41.8 & 41.4 & 16.8 \\
Consolidation-edema pattern            & 43.9 & 0.717 & 0.308 & 31.0 & 54.8 & 14.1 \\
Multifocal patchy bilateral infiltrates & 46.5 & 0.735 & 0.286 & 44.8 & 42.9 & 12.3 \\
Upper-lobe opacities                    & 47.8 & 0.736 & 0.284 & 37.5 & 56.4 &  6.0 \\
Explained by atelectasis alone          & 48.8 & 0.737 & 0.289 & 50.6 & 36.4 & 13.0 \\
Explained by nodules alone              & 50.0 & 0.746 & 0.272 & 45.4 & 53.7 &  0.9 \\
Bilateral aspiration pneumonia          & 50.0 & 0.753 & 0.265 & 45.9 & 51.4 &  2.6 \\
Atelectasis with superimposed process   & 52.7 & 0.760 & 0.260 & 28.1 & 65.1 &  6.8 \\
Purely interstitial pattern             & 52.0 & 0.760 & 0.260 & 36.0 & 55.4 &  8.6 \\
Bilateral airspace opacities            & 56.1 & 0.772 & 0.248 & 37.7 & 30.5 & 31.8 \\
Basilar and non-basilar opacities       & 54.5 & 0.772 & 0.248 & 23.4 & 58.3 & 18.3 \\
Bilateral pneumonia                     & 56.7 & 0.785 & 0.231 & 47.7 & 42.1 & 10.2 \\
Purely vascular pattern                 & 58.5 & 0.787 & 0.235 & 46.6 & 27.8 & 25.6 \\
Perihilar opacities                     & 59.6 & 0.804 & 0.213 & 21.1 & 63.3 & 15.5 \\
Explained by effusion alone             & 61.7 & 0.805 & 0.214 & 70.0 & 25.2 &  4.7 \\
Middle-lobe opacities                   & 60.7 & 0.808 & 0.207 & 27.5 & 66.6 &  6.0 \\
Ground-glass edema pattern              & 62.4 & 0.816 & 0.199 & 10.5 & 74.0 & 15.5 \\
Lower-lobe opacities                    & 63.7 & 0.816 & 0.201 & 28.5 & 36.6 & 35.0 \\
Unilateral-only findings                & 64.3 & 0.816 & 0.203 & 58.4 & 21.8 & 19.8 \\
\bottomrule
\end{tabular}%
}

\begin{minipage}{0.97\textwidth}
\small
\textit{Note:} For each factor, unanimity, mean pairwise agreement, and mean normalized entropy were first calculated separately within each model-temperature combination and then averaged across the four configurations. Each pooled factor-level estimate therefore summarizes 1,000 report-by-configuration evaluations (250 reports $\times$ 4 model-temperature combinations). Marginal distributions of CONTRADICTED, NO DATA, and CONFIRMED were calculated from all 5,000 generations per factor (250 reports $\times$ 4 configurations $\times$ 5 generations). Percentages for the three response categories may not sum to exactly 100\% because of rounding.
\end{minipage}
\end{table}

\begin{figure}[htbp]
\centering
\includegraphics[width=\textwidth]{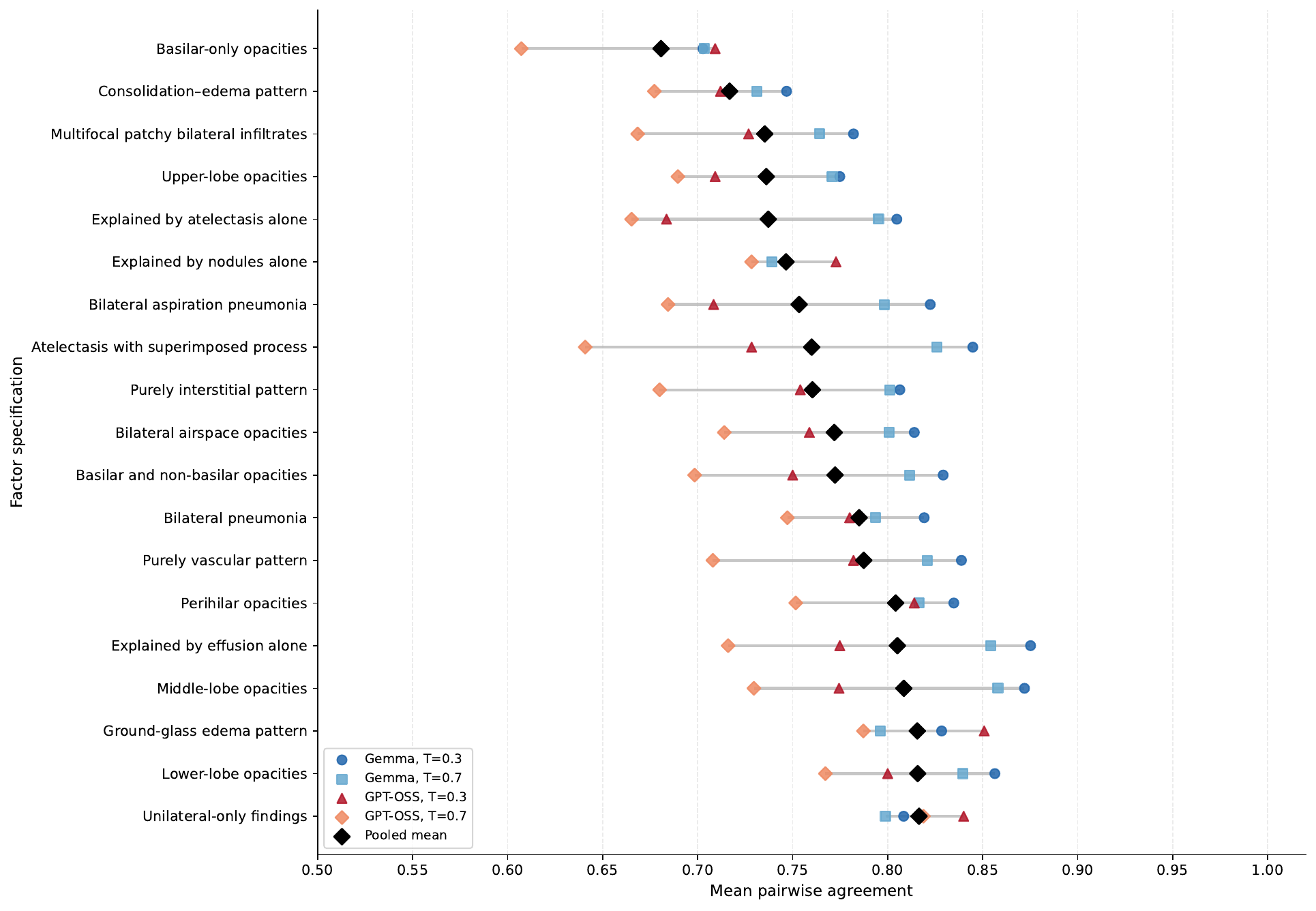}
\caption{
Factor-level repeatability across model-temperature combinations in the external MIMIC-CXR cohort. 
For each of the 19 clinician-authored factor specifications, colored markers indicate mean pairwise agreement across five repeated generations within each model-temperature combination. Black diamonds indicate the pooled mean across the four configurations, and horizontal gray line segments indicate the observed minimum and maximum configuration-specific values. Factors are ordered by pooled mean pairwise agreement. Higher values indicate greater repeated-generation consistency.
}
\label{fig:mimic_factor_repeatability_by_configuration}
\end{figure}

\begin{table}[htbp]
\centering
\caption{Factor-level observed and chance-corrected agreement
in the external MIMIC-CXR cohort.}
\label{tab:mimic_chance_corrected_agreement}

\resizebox{\textwidth}{!}{%
\begin{tabular}{@{}lccc@{}}
\toprule
Factor & Mean pairwise agreement &
Mean Fleiss' $\kappa$ & Mean Gwet's AC1 \\
\midrule
Ground-glass edema pattern              & 0.816 & 0.530 & 0.767 \\
Middle-lobe opacities                   & 0.808 & 0.600 & 0.748 \\
Explained by effusion alone             & 0.805 & 0.561 & 0.746 \\
Unilateral-only findings                & 0.816 & 0.670 & 0.745 \\
Perihilar opacities                     & 0.804 & 0.593 & 0.738 \\
Lower-lobe opacities                    & 0.816 & 0.719 & 0.726 \\
Bilateral pneumonia                     & 0.785 & 0.631 & 0.697 \\
Purely vascular pattern                 & 0.787 & 0.659 & 0.690 \\
Atelectasis with superimposed process   & 0.760 & 0.513 & 0.681 \\
Basilar and non-basilar opacities       & 0.772 & 0.602 & 0.681 \\
Purely interstitial pattern             & 0.760 & 0.540 & 0.675 \\
Bilateral aspiration pneumonia          & 0.753 & 0.527 & 0.667 \\
Explained by nodules alone              & 0.746 & 0.475 & 0.666 \\
Bilateral airspace opacities            & 0.772 & 0.650 & 0.662 \\
Upper-lobe opacities                    & 0.736 & 0.500 & 0.641 \\
Multifocal patchy bilateral infiltrates & 0.735 & 0.540 & 0.628 \\
Explained by atelectasis alone          & 0.737 & 0.549 & 0.626 \\
Consolidation-edema pattern            & 0.717 & 0.507 & 0.603 \\
Basilar-only opacities                  & 0.681 & 0.485 & 0.537 \\
\bottomrule
\end{tabular}%
}

\begin{minipage}{0.95\textwidth}
\small
\textit{Note:} Mean pairwise agreement, Fleiss' $\kappa$, and Gwet's AC1 are presented for the 19 clinician-authored factor specifications. Each factor was evaluated across 250 reports, with five independent generations per report-factor pair under each of four model-temperature combinations. Agreement coefficients were calculated separately within each model-temperature combination Reported factor-level values are arithmetic means of the four configuration-specific estimates rather than coefficients recalculated after pooling generations. Factors are ordered by descending mean Gwet's AC1. These measures characterize repeated-generation agreement and do not establish clinical correctness or specification validity.
\end{minipage}
\end{table}

\begin{figure}[h]
\centering
\includegraphics[width=\textwidth]
{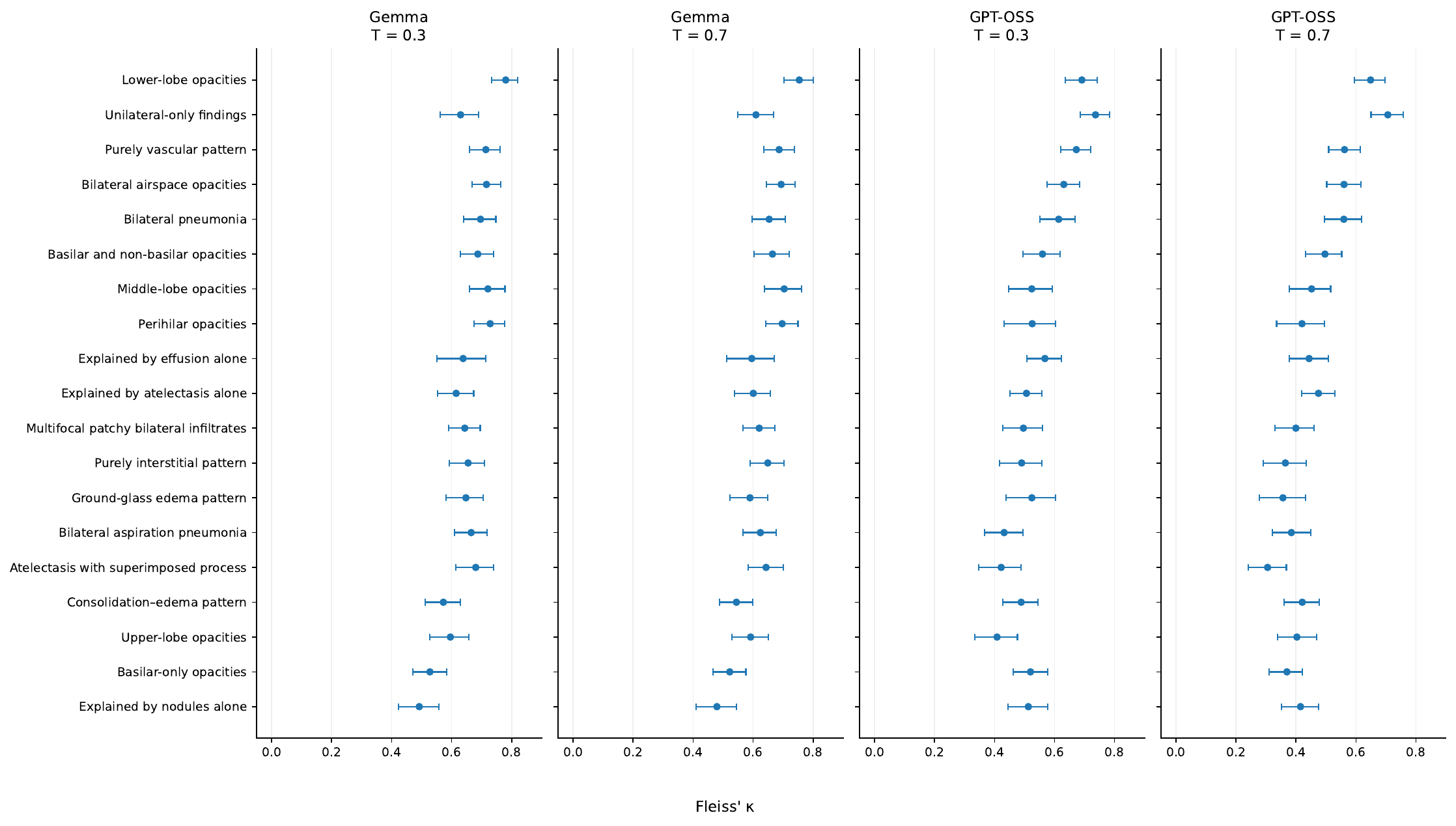}
\caption{Factor-level chance-corrected agreement across model-temperature combinations in the external MIMIC-CXR cohort. Points represent Fleiss' $\kappa$ for each of the 19 factor specifications under each model-temperature combination. Horizontal error bars represent 95\% percentile confidence intervals obtained from 2,000 report-level bootstrap resamples, preserving
the five repeated generations within each sampled report-factor evaluation. Factors are displayed in a common order based on mean Fleiss' $\kappa$ across the four configurations. Shortened factor labels are used for readability; full clinician-authored specifications are provided in Supplementary Table~\ref{tab:factor_mapping}.}
\label{fig:mimic_factor_kappa_bootstrap}
\end{figure}

\begin{figure}[htbp]
    \centering
    \includegraphics[width=\textwidth]
    {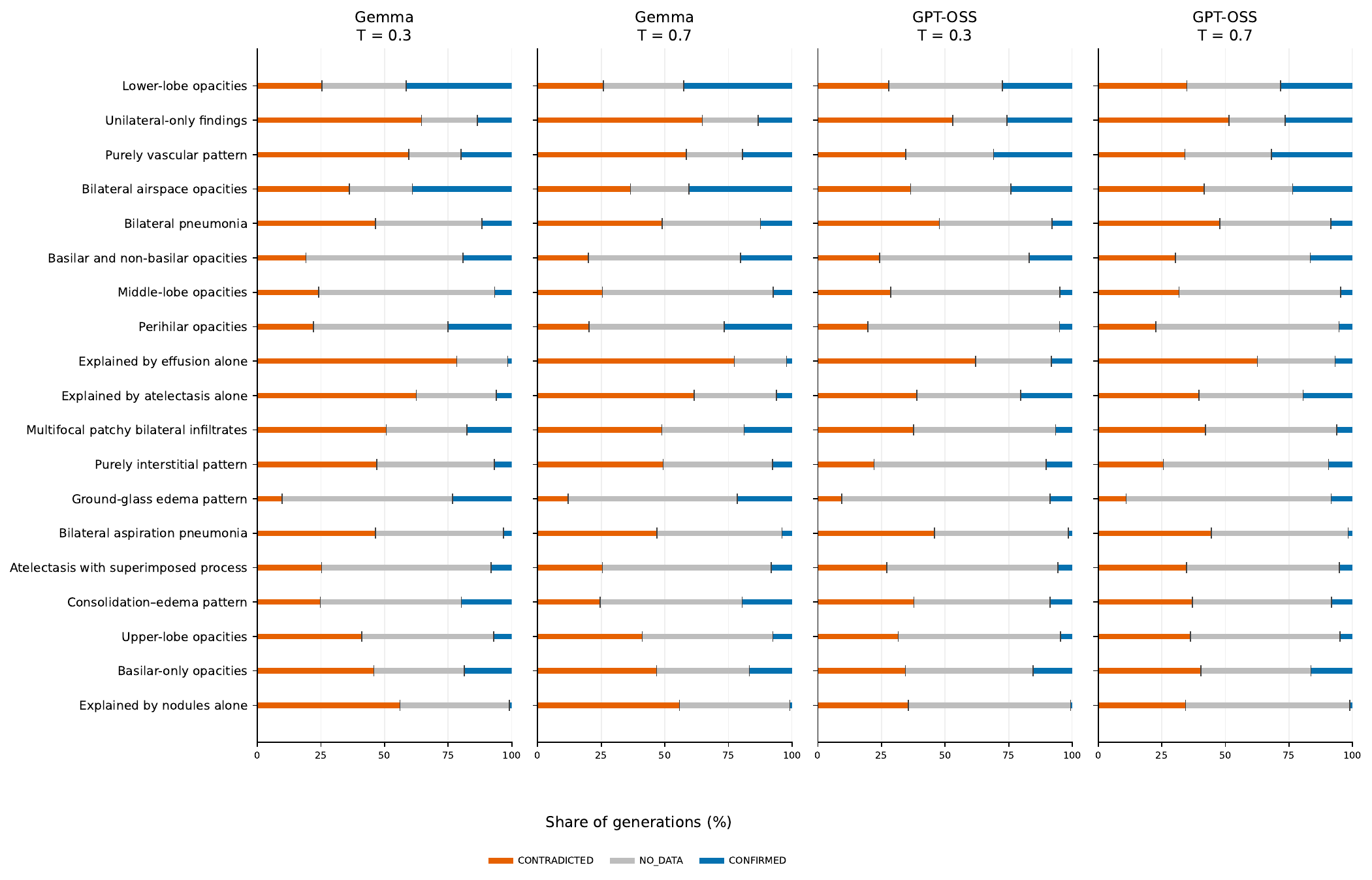}
    \caption{Marginal categorical response composition across factor specifications and model-temperature combinations in the external MIMIC-CXR cohort. Colored segments represent the percentage of individual generations classified as CONTRADICTED, NO DATA, or CONFIRMED for each factor within each model-temperature combination. Each distribution comprises 1,250 generations (250 reports $\times$ 5 repetitions). Factors are displayed in the same
    order as Supplementary Figure~\ref{fig:mimic_factor_kappa_bootstrap} to facilitate comparison between marginal response composition and chance-corrected agreement. Shortened factor labels are used for readability; full clinician-authored specifications are provided in Supplementary Table~\ref{tab:factor_mapping}.}
    \label{fig:mimic_factor_response_composition}
\end{figure}

\begin{table}[h]
\centering
\caption{Temperature robustness of factor-level repeatability
across the 19 factor specifications in the external
MIMIC-CXR cohort.}
\label{tab:mimic_temperature_robustness}

\begin{tabular}{@{}llcccc@{}}
\toprule
Model & Metric & Mean at 0.3 & Mean at 0.7 &
Mean $\Delta$ & Spearman's $\rho$ \\
\midrule
Gemma-4-E4B & Mean pairwise agreement
& 0.811 & 0.796 & -0.015 & 0.933 \\
Gemma-4-E4B & Unanimity (\%)
& 62.358 & 59.116 & -3.242 & 0.964 \\
Gemma-4-E4B & Mean normalized entropy
& 0.205 & 0.221 & +0.017 & 0.970 \\
\midrule
GPT OSS 20B & Mean pairwise agreement
& 0.759 & 0.709 & -0.050 & 0.882 \\
GPT OSS 20B & Unanimity (\%)
& 52.126 & 42.926 & -9.200 & 0.857 \\
GPT OSS 20B & Mean normalized entropy
& 0.262 & 0.317 & +0.055 & 0.918 \\
\bottomrule
\end{tabular}

\begin{minipage}{0.95\textwidth}
\small
\textit{Note:} Temperature robustness was evaluated separately for each model across the 19 factor
specifications in the external MIMIC-CXR cohort (250 reports). Mean values represent averages of
the factor-level estimates at each temperature. Mean $\Delta$ represents the average within-factor
difference (temperature 0.7 minus temperature 0.3); unanimity differences are expressed in percentage points. Spearman's $\rho$ measures correspondence in relative factor ordering between temperatures, not the statistical significance of temperature-associated differences. Negative differences in agreement and unanimity indicate reduced repeatability at temperature 0.7, whereas positive differences in entropy indicate greater response variability. These metrics characterize
repeated LLM interpretations rather than clinical correctness or specification validity.
\end{minipage}
\end{table}
\section{TRIPOD-LLM Reporting Guideline}\label{tripod-llm}

\setlength{\LTpost}{0em}
\begin{longtable}{p{0.2\textwidth} l p{0.3\textwidth} l p{0.1\textwidth} l }
   % \caption{Tripod LLM}
    \label{tab:TRIPOD-LLM} \\
% --- Header (repeats on every page) ---
    \toprule
    Section & Item & Description & Research Design & LLM task & Page \\
    \midrule
    \endfirsthead

    \multicolumn{6}{l}{\tablename~\thetable{} -- continued from previous page}\\
    \toprule
    Section & Item & Description & Research Design & LLM task & Page \\
    \midrule
    \endhead

    % --- Footer on every page ---
    \midrule
    \multicolumn{6}{r}{\emph{Continued on next page}}\\
    \endfoot

    \bottomrule
    \endlastfoot

     \midrule
     Title & 1 & Identify the study as developing, fine-tuning and/or evaluating the performance of an LLM, specifying the task, the target population and the outcome to be predicted. & All & All & 1 \\
     Abstract &  2 & See TRIPOD-LLM for abstracts. & All & All & 1-2 \\
     \midrule
    \multicolumn{3}{l}{\textbf{Introduction}} \\
    \multirow{2}{4em}{Background} & 3a & Explain the healthcare context/use case (for example, administrative, diagnostic, therapeutic and clinical workflow) and rationale for developing or evaluating the LLM, including references to existing approaches and models. & All & All & 2 \\
    & 3b & Describe the target population and the intended use of the LLM in the context of the care pathway, including its intended users in current gold standard practices. & E/H & All & 2 \\
    Objectives & 4 & Specify the study objectives, including whether the study describes the initial development, fine-tuning or validation of an LLM (or multiple stages). & All & All &  2 \\
    \midrule
    \multicolumn{3}{l}{\textbf{Methods}} \\
    \multirow{5}{4em}{Data} & 5a & Describe the sources of data separately for the training, tuning and/or evaluation datasets and the rationale for using these data (for example, web corpora, clinical research/trial data, EHR data or unknown). & All & All &  5 \\
    & 5b & Describe the relevant data points and provide a quantitative and qualitative description of their distribution and other relevant descriptors of the dataset. & All & All &  5 \\
    & 5c & Specifically state the date of the oldest and newest item of text used in the development process (training, fine-tuning and reward modeling) and the evaluation datasets. & All & All &   NR  \\
    & 5d & Describe any data preprocessing and quality checking, including whether this was similar across text corpora, institutions and relevant sociodemographic groups. & All & All &   5  \\
    & 5e & Describe how missing and imbalanced data were handled and provide reasons for omitting any data. & All & All &  5  \\
    \multirow{5}{4em}{Analytical Methods} & 6a & Report the LLM name, version and last date of training. & All & All & 6 \\
    & 6b & Report details of the LLM development process, such as LLM architecture, training, fine-tuning procedures and alignment strategy and alignment goals. & M/D & All & N/A \\
    & 6c & Report details of how the text was generated using the LLM, including any prompt engineering and inference settings (for example, seed, temperature, max token length and penalties). & M/D/E & All & 6 \\
    & 6d & Specify the initial and postprocessed output of the LLM (for example, probabilities, classification and unstructured text). & All & All & 6 \\
    & 6e & Provide details and rationale for any classification, and if applicable, how the probabilities were determined and thresholds identified. & All & C/OF & 6 \\
    \multirow{5}{4em}{LLM Output} & 7a & Include metrics that capture the quality of generative outputs, such as consistency, relevance, accuracy and presence/type of errors compared to gold standards. & All & QA, IR, DG, SS, \& MT & 6-8 \\
    & 7b & Report the outcome metrics' relevance to the downstream task at deployment time and, where applicable, the correlation of metric to human evaluation of the text. & E/H & All & 6-8 \\
    & 7c & Clearly define the outcome, how the LLM predictions were calculated, the date of inference for closed-source LLMs and evaluation metrics. & E/H & All & 6-8 \\
    & 7d & If outcome assessment requires subjective interpretation, describe the qualifications of the assessors, any instructions provided, relevant information on demographics of the assessors and interassessor agreement. & All & All & N/A \\
    & 7e & Specify how performance was compared to other LLMs, humans and other benchmarks or standards. & All & All & N/A \\
    \multirow{3}{4em}{Annotation} & 8a & If annotation was done, report how the text was labeled, including providing specific annotation guidelines with examples. & All & All & N/A \\
    & 8b & If annotation was done, report how many annotators labeled the dataset(s), including the proportion of data in each dataset that was annotated by more than one annotator, and the interannotator agreement. & All & All & N/A \\
    & 8c & If annotation was done, provide information on the background and experience of the annotators or the characteristics of any models involved in labeling. & All & All & N/A \\
    \multirow{2}{4em}{Prompting} & 9a & If research involved prompting LLMs, provide details on the processes used during prompt design, curation and selection. & All & All & 5 \\
    & 9b & If research involved prompting LLMs, report what data were used to develop the prompts. & All & All & 5 \\
    Summarization & 10 & Describe any preprocessing of the data before summarization. & All & SS & N/A \\
    Instruction tuning/alignment & 11 & If instruction tuning/alignment strategies were used, what were the instructions, data and interface used for evaluation, and what were the characteristics of the populations doing the evaluation? & M/D & All & N/A \\
    Compute & 12 & Report compute, or proxies thereof (for example, time on what and how many machines, cost on what and how many machines, inference time, floating-point operations per second). & M/D/E & All & NR \\
    Ethical approval & 13 & Name the institutional research board or ethics committee that approved the study and describe the participant-informed consent or the ethics committee waiver of informed consent. & All & All & 8-9 \\
    \multirow{6}{4em}{Open science} & 14a & Give the source of funding and the role of the funders for the present study. & All & All & 21 \\
    & 14b & Declare any conflicts of interest and financial disclosures for all authors. & All & All & 21  \\
    & 14c & Indicate where the study protocol can be accessed or state that a protocol was not prepared. & H & All & NR  \\
    & 14d & Provide registration information for the study, including register name and registration number, or state that the study was not registered. & H & All & NR  \\
    & 14e & Provide details of the availability of the study data. & All & All & 21  \\
    & 14f & Provide details of the availability of the code to reproduce the study results. & All & All & NR  \\
    Public involvement & 15 & Provide details of any patient and public involvement during the design, conduct, reporting, interpretation or dissemination of the study or state no involvement. & H & All & NR \\
    \multicolumn{3}{l}{\textbf{Results}} \\
    \multirow{4}{4em}{Participants} & 16a & When using patient/EHR data, describe the flow of text/EHR/patient data through the study, including the number of documents/questions/participants with and without the outcome/label. & E/H & All & 5 \\
    & 16b & When using patient/EHR data, report the characteristics overall and for each data source or setting and development/evaluation splits, including the key dates, key characteristics and sample size. & E/H & All & 5 \\
    & 16c & For LLM evaluation that includes clinical outcomes, show a comparison of the distribution of important clinical variables that may be associated with the outcome between development and evaluation data. & E/H & All & N/A \\
    & 16d & When using patient/EHR data, specify the number of participants and outcome events in each analysis. & E/H & All & 5 \\
    Performance & 17 & Report LLM performance according to prespecified metrics and/or human evaluation. & All & All & 9-16; S2-S6 \\
    LLM updating & 18 & If applicable, report the results from any LLM updating, including the updated LLM and subsequent performance. & All & All & N/A \\
    \multicolumn{3}{l}{\textbf{Discussion}} \\
    Interpretation & 19a & Give an overall interpretation of the main results, including issues of fairness in the context of the objectives and previous studies. & All & All & 17-20 \\
    Limitations & 19b & Discuss any limitations of the study and their effects on any biases, statistical uncertainty and generalizability. & All & All & 20 \\
    \multirow{5}{4em}{Usability of the LLM in context} & 19c & Describe any known challenges in using data for the specified task and domain context with reference to representation, missingness, harmonization and bias. & E/H & All & 20 \\
    & 19d & Define the intended use for the implementation under evaluation, including the intended input, end-user and level of autonomy/human oversight. & E/H & All & 19-21 \\
    & 19e & If applicable, describe how poor quality or unavailable input data should be assessed and handled when implementing the LLM. & E/H & All & N/A \\
    & 19f & If applicable, specify whether users will be required to interact in the handling of the input data or use of the LLM, and what level of expertise is required of users. & E/H & All & N/A \\
    & 19g & Discuss any next steps for future research, with a specific view of the applicability and generalizability of the LLM. & All & All & 20-21 \\
         
\end{longtable}
\noindent\hspace*{1em}%
{\footnotesize\textit{Abbreviations:} NR, not reported; N/A, not applicable.}

\end{document}